%% file: main.tex
\documentclass[10pt,twocolumn,letterpaper]{article}
\ifdefined\pdfminorversion\pdfminorversion=7\relax\fi
\PassOptionsToPackage{table}{xcolor}
\usepackage[pagenumbers]{cvpr}
\usepackage{pifont,multirow,tikz,ifthen,array,arydshln,multicol}
\definecolor{cvprblue}{rgb}{0.21,0.49,0.74}
\usepackage[breaklinks,colorlinks,allcolors=cvprblue]{hyperref}

\title{LFP V2: Adaptive Light Field Primitive for Generalized Novel View Synthesis}
\author{Liang Chen\quad Jiahui Ning\quad Xun Jiang\quad Yi Bin\quad Pengpeng Zeng\quad Xing Xu\\[4pt]
  Tongji University}
\hypersetup{
  pdftitle={LFP V2: Adaptive Light Field Primitive for Generalized Novel View Synthesis},
  pdfauthor={Liang Chen, Jiahui Ning, Xun Jiang, Yi Bin, Pengpeng Zeng, Xing Xu},
  pdfsubject={Novel view synthesis with adaptive light field primitives},
  bookmarksnumbered=true
}

\definecolor{cbest}{rgb}{1.0,0.55,0.55}
\definecolor{csnd}{rgb}{1.0,0.78,0.52}
\definecolor{ctrd}{rgb}{1.0,0.95,0.62}
\newcommand{\fst}[1]{\cellcolor{cbest}#1}
\newcommand{\snd}[1]{\cellcolor{csnd}#1}
\newcommand{\thd}[1]{\cellcolor{ctrd}#1}

\begin{document}
\maketitle
\input{sec/0_abstract}    
\input{sec/1_intro}
\input{sec/2_relatework}
\input{sec/3_method.tex}
\input{sec/5_exp.tex}
\input{sec/6_conclusion.tex}

\pdfbookmark[1]{LLM Usage Statement}{llm}
\section*{LLM Usage Statement}

We used generative AI tools (Claude Opus 5.5) to assist with writing: drafting and revising
prose in the main paper and the supplementary material, improving clarity and
grammar, and formatting tables and figure captions in \LaTeX. Every claim,
number, equation, and citation in the resulting text was written or verified
by the authors against the implementation and the cited sources.
We used generative AI tools to assist with code, specifically, e.g. evaluation scripts. Such code was read
and tested by the authors.
We did not use generative AI tools for research ideation or experimental
design. Retrieval of related work was carried out by the authors; where a tool was used to surface candidate references, each was located and read in the original before being cited.

We take responsibility for the final content of this work, including text,
claims, and artifacts produced with the aid of generative AI.

{
    \small
    \pdfbookmark[1]{References}{refs}
    \bibliographystyle{ieeenat_fullname}
    \bibliography{main}
}

\clearpage
\twocolumn[{%
  \centering
  \pdfbookmark[1]{Supplementary Material}{supplement}
  {\Large\bfseries Supplementary Material\par}
  \vspace{1em}
}]
\input{sec/supplementary}
\end{document}

%% file: sec/0_abstract.tex
\begin{abstract}
This work presents an improved Light Field Primitive (LFP)~\cite{chen2026light} framework, dubbed LFP V2, for novel view synthesis. LFP represents scenes with differentiable primitives in 4D ray space using a few shared two-plane atlases, but lacks per-primitive adaptivity in both ray-space parameterization and view-dependent contribution: atlas orientations are fixed by the training-view distribution and shared across many primitives, making them suboptimal for individual primitives; and a primitive's compositing contribution is not explicitly modulated by the query direction, which can cause artifacts commonly encountered in image-based rendering.
LFP V2 introduces per-primitive adaptivity in both aspects: it replaces shared atlases with learnable primitive-specific local charts, adapting each primitive's ray-space parameterization; and it uses learnable angular windows with a heavy-tailed falloff, allowing each primitive to favor query rays near a learned preferred direction while retaining contributions at larger offsets.
LFP V2 extends support to panoramic cameras alongside pinhole and fisheye. Experiments demonstrate consistent improvements over the original LFP and competitive results against current arts.
\end{abstract}

%% file: sec/1_intro.tex
\section{Introduction}
\label{sec:intro}
Novel view synthesis (NVS) aims to reconstruct scene appearance from a set of posed images and render photorealistic views from unseen viewpoints. Recent advances in neural radiance fields (NeRF)~\cite{mildenhall2021nerf} and 3D Gaussian Splatting (3DGS)~\cite{kerbl20233d} have substantially improved rendering quality and efficiency. NeRF represents a scene as a continuous radiance field in 3D space and evaluates it along camera rays, whereas 3DGS represents the scene using optimizable 3D Gaussians that are projected and composited in screen space. Despite their different rendering mechanisms, both approaches anchor their scene representations in 3D space and rely on mappings between the scene representation and camera rays. However, many imaging effects, such as anti-aliasing and defocus, are intrinsically associated with the ray bundles observed by a camera. Incorporating these effects into 3D-anchored representations often requires additional mediations: filtering, explicit imaging models, or modifications to the rendering pipeline~\cite{barron2022mip,bemana2022eikonal,yu2024mip,wang2025dof,wu20253dgut}.

\begin{figure}[t]
    \centering
    \includegraphics[width=\linewidth]{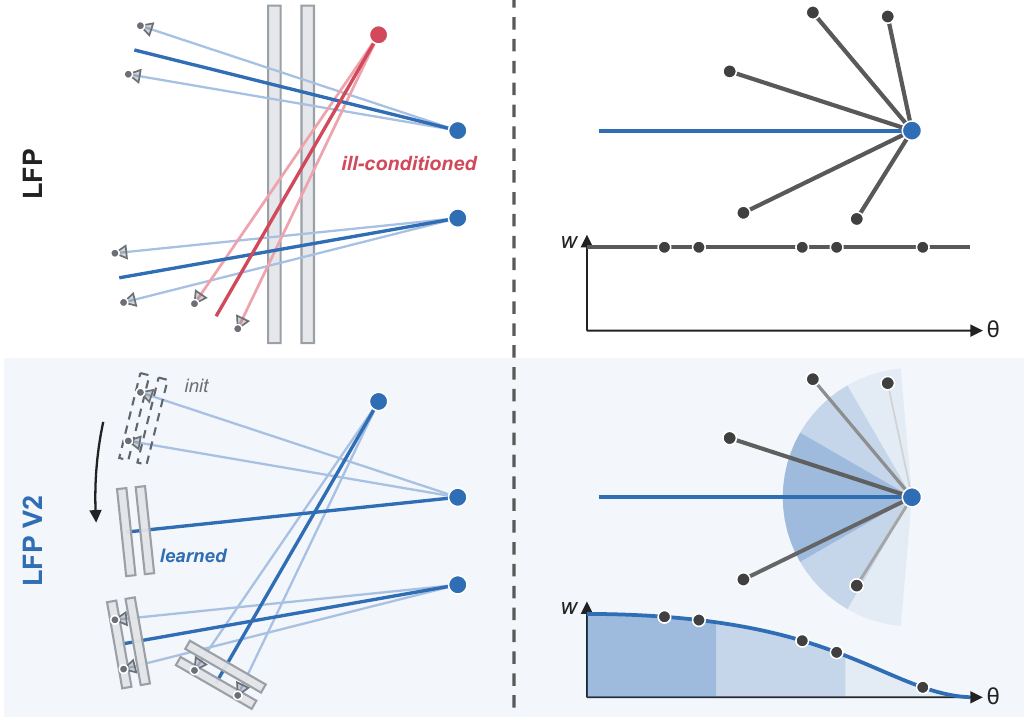}
    \vspace{0.5mm}
    \makebox[\linewidth][c]{%
        \begin{minipage}[t]{0.5\linewidth}
            \centering
            \footnotesize (a) Ray-space parameterization
        \end{minipage}%
        \begin{minipage}[t]{0.5\linewidth}
            \centering
            \footnotesize (b) View-dependent contribution
        \end{minipage}%
    }
    \vspace{-0.5cm}
    \caption{\textbf{LFP~\cite{chen2026light} vs.\ LFP V2.}
    (a) Thin lines: rays in a primitive's ray group; thick line: anchor ray; paired bars: \(uv\) and \(st\) planes. LFP uses shared, fixed planes to index all primitives. During optimization, some anchor rays may become nearly parallel to the planes (red), resulting in ill-conditioned coordinates.
    LFP V2 assigns each primitive its own local chart, initialized from the training views (dashed). Each chart can be independently optimized to adapt the primitive's ray-space coordinate system (solid).
    (b) Query rays response to a primitive (anchor ray in blue).
    LFP has no angular weight ($w\equiv1$); LFP V2 weights each query by its angular offset $\theta$ with a learnable Cauchy window (shaded).}
    \label{fig:tease}
    \vspace{-0.5cm}
\end{figure}

An alternative is to represent a scene directly in the 4D ray space of the classical two-plane light field~\cite{levoy1996light}, where each ray is indexed by its intersections with two parallel planes. Classical light fields, however, require dense ray sampling, resulting in substantial storage costs and limited flexibility when synthesizing views outside the captured coverage. Light Field Primitives (LFP)~\cite{chen2026light} address these limitations by representing a scene with a compact set of differentiable primitives, each encoding a group of rays in the two-plane parameterization. A query ray interacts with these primitives according to its correspondence with the ray groups, enabling direct optimization from posed images without explicit 3D scene geometry. Moreover, imaging effects such as anti-aliasing, defocus, and refraction can be handled within a single rendering framework.

Despite these advantages, the original LFP lacks per-primitive adaptivity in two aspects: ray-space parameterization and view-dependent contribution.
First, LFP represents primitives using a small set of two-plane atlases, whose orientations are determined by clustering the training-view directions. Although multiple atlases alleviate the degeneracy of using a single plane pair, the same set of plane pairs is shared across multiple primitives and remains fixed throughout optimization. Consequently, individual primitives cannot independently adjust their ray-space coordinate systems to accommodate their own geometric configurations. In extreme cases, an anchor ray may become nearly parallel to its assigned atlas planes during optimization, leading to ill-conditioned ray-space coordinates, as illustrated in Fig.~\ref{fig:tease} (a). To address this limitation, LFP V2 replaces the shared, fixed atlases with learnable local charts, allowing each primitive to independently adapt its coordinate system through the optimization of its plane pair.

Second, LFP models view-dependent appearance through anisotropic spherical Gaussians (ASGs)~\cite{xu2013anisotropic}, but does not explicitly modulate a primitive's compositing contribution according to the query direction. These two mechanisms serve distinct purposes: appearance modeling changes a primitive's radiance, whereas contribution weighting controls both its influence on the rendered color and the transmittance to primitives behind it.
Classical image-based rendering (IBR) methods observe that, when the geometry is approximated or the reflectance is non-Lambertian, source views captured far in angle from the query produce artifacts; they therefore favor views closer in angle to the query, with weights that vary smoothly~\cite{debevec1996modeling,buehler2001unstructured}. Inspired by this practice, we equip each primitive with a learnable angular window defined in its local chart, which favors query rays near a learned preferred direction, initialized at the primitive's anchor-ray direction, while its heavy-tailed Cauchy falloff retains contributions at larger offsets, enabling its compositing contribution adapts to the query direction (as shown in Fig.~\ref{fig:tease} (b)).

Beyond these modeling improvements, LFP V2 extends the camera support of the original LFP to panoramic cameras, in addition to pinhole and fisheye cameras. This extension is enabled by LFP's ray-space formulation, in which the camera model only determines the 4D ray associated with each pixel, while primitive–ray interactions are handled directly in ray space. We evaluate LFP V2 across all three camera types, as well as on more general rendering tasks, including mip-aliasing, defocus deblurring, and refractive NVS. Experiments demonstrate consistent improvements over the original LFP and competitive performance with current methods across these settings.

In summary, our contributions are as follows:
\begin{itemize}
    \item
    We replace the shared, fixed-plane atlases in the original LFP with learnable local charts for individual primitives, allowing each primitive to adapt its ray-space parameterization rather than relying on a predefined global partition.

    \item
    Inspired by classical image-based rendering, we introduce learnable angular windows with a heavy-tailed Cauchy falloff that let each primitive favor query rays near a learned preferred direction, modulating its compositing contribution accordingly.

    \item
    We extend LFP to panoramic cameras alongside pinhole and fisheye cameras, and demonstrate competitive results across all three camera settings as well as in mip-aliasing, defocus deblurring, and refractive NVS.
\end{itemize}

%% file: sec/2_relatework.tex
\section{Related Work}
\label{sec:related}

\begin{table}[t]
\centering
\small
\caption{\textbf{One renderer, many settings.} \ding{51}: supported by the base renderer; $\circ$: a change within the base renderer; $+$: a dedicated new renderer, with representative methods cited. $\dagger$: new in LFP V2.}
\vspace{-0.2cm}
\label{tab:settings}
\scalebox{0.94}{
\begin{tabular}{@{}lllc@{}}
\toprule
 & NeRF family & 3DGS family & LFP family \\
\midrule
Real-time rendering & \ding{55} & \ding{51} & \ding{51} \\
Fisheye & \ding{51} & $+$~\cite{liao2024fisheye,wu20253dgut} & \ding{51} \\
Anti-aliasing & $+$~\cite{barron2021mip} & $+$~\cite{yu2024mip} & $\circ$ \\
Defocus & $+$~\cite{ma2022deblur,wu2022dof} & $+$~\cite{wang2025dof,lee2024deblurring} & $\circ$ \\
Panorama$^\dagger$ & \ding{51} & $+$~\cite{lee2024odgs,li2025omnigs} & $\circ$ \\
Refraction & $+$~\cite{bemana2022eikonal} & $+$~\cite{moenne20243d,shi2026rt} & \ding{51} \\
\bottomrule
\end{tabular}}
\vspace{-0.5cm}
\end{table}

\noindent\textbf{Novel view synthesis.}
NeRF~\cite{mildenhall2021nerf} and 3DGS~\cite{kerbl20233d} are two dominant paradigms for NVS. NeRF represents scenes as continuous radiance fields queried along camera rays, with subsequent work improving rendering efficiency and scale-aware reconstruction through spatial encodings and multiscale representations~\cite{muller2022instant,fridovich2022plenoxels,chen2022tensorf,barron2021mip,barron2022mip,barron2023zip}. In contrast, 3DGS represents scenes with anisotropic 3D Gaussians rendered through projection and alpha compositing, with follow-up work refining primitive projection, anti-aliasing, and attribute representations~\cite{huang20242d,yu2024mip,lu2024scaffold}. In both families, view dependence is primarily modeled through appearance, while primitive density or opacity typically remains shared across viewing directions. Their reliance on 3D representations also requires camera-specific handling for non-pinhole cameras, including fisheye and omnidirectional imaging~\cite{liao2024fisheye,wu20253dgut,lee2024odgs,li2025omnigs}. LFP~\cite{chen2026light} instead represents scenes directly with differentiable primitives in 4D ray space, allowing different camera models to share the same rendering framework, a property that LFP V2 extends to panoramic cameras (a comprehensive comparison is in~Tab.~\ref{tab:settings}).

\noindent\textbf{Ray-space representations.}
Classical light field rendering represents radiance as a function of rays parameterized by their intersections with two planes~\cite{levoy1996light,gortler1996lumigraph}. Multiple plane pairs can cover rays that are poorly conditioned under a single parameterization~\cite{levoy1996light}, while global alternatives use spherical or Pl{\"u}cker-coordinate representations~\cite{camahort1998uniformly,sitzmann2021light}. Although light fields naturally support ray-based effects such as refocusing and prefiltering~\cite{isaksen2000dynamically,ng2005light,levoy1996light}, dense sampling is required for high-quality reconstruction~\cite{chai2000plenoptic}. Layered representations and neural light fields reduce this burden by representing or compressing ray-dependent appearance in other forms~\cite{zhou2018stereo,mildenhall2019local,wizadwongsa2021nex,sitzmann2021light,attal2022learning}.

\noindent\textbf{Light field primitives.}
LFP~\cite{chen2026light} brings the explicit 4D ray-space representation into a differentiable primitive-based framework optimized from posed images. However, its design leaves two limitations. First, each primitive is assigned to one of a few shared atlases whose orientations are fixed by clustering the training-view directions. These global orientations may not suit the viewing distribution of individual primitives during optimization.
Second, although LFP models view-dependent radiance through ASG lobes, its compositing contribution depends on ray-space correspondence without explicit angular modulation. In contrast, classical IBR weights source-view contributions according to their angular proximity to the target view to reduce artifacts from blending observations captured from disparate directions~\cite{debevec1996modeling,buehler2001unstructured}, and neural IBR methods learn such weights from data~\cite{wang2021ibrnet,suhail2022light}. LFP V2 addresses both limitations at the primitive level, using learnable local charts to adapt ray-space parameterization and learnable angular windows to modulate view-dependent contributions.

%% file: sec/3_method.tex
\section{Preliminaries: LFP\texorpdfstring{~\cite{chen2026light}}{} for NVS}
\label{sec:prelim}

LFP~\cite{chen2026light} represents a scene with primitives defined in 4D ray space rather than in 3D space~\cite{mildenhall2021nerf,kerbl20233d}. This section brifely review the components on which LFP V2 builds.

\noindent\textbf{Two-plane parameterization.}
LFP adopts the two-plane parameterization of classical light fields~\cite{levoy1996light}. A unit normal $\mathbf{n}$ with orthonormal tangent basis $\mathbf{e}_1,\mathbf{e}_2$ fixes a pair of parallel planes one unit apart, the $uv$ plane $\mathbf{n}^\top\mathbf{y}=0$ and the $st$ plane $\mathbf{n}^\top\mathbf{y}=1$. A ray $\mathbf{X}(\lambda)=\mathbf{o}+\lambda\mathbf{d}$, with origin $\mathbf{o}$ at the camera center and direction $\mathbf{d}=RK^{-1}(x,y,1)^{\top}$ determined by the camera intrinsics $K$, rotation $R$, and pixel coordinates $(x,y)$, is indexed by the tangential coordinates of its two intersections,
\begin{equation}
\mathbf{x}=(u,v,s,t)=\big(\Pi(\mathbf{X}(\lambda_0)),\,\Pi(\mathbf{X}(\lambda_1))\big),
\label{eq:twoplane}
\end{equation}
where $\lambda_0=-\frac{\mathbf{n}^\top\mathbf{o}}{\mathbf{n}^\top\mathbf{d}}$, $\lambda_1=\lambda_0+\frac{1}{\mathbf{n}^\top\mathbf{d}}$, and $\Pi(\mathbf{y})=(\mathbf{e}_1^\top\mathbf{y},\mathbf{e}_2^\top\mathbf{y})$.
Together, the plane pair and tangent basis define a 4D ray-space coordinate system, mapping each 3D ray to its four-dimensional coordinates $\mathbf{x}=(u,v,s,t)$.
A single plane pair cannot index rays nearly parallel to its planes. LFP therefore fixes 16 such ray-space coordinate systems, called atlases, before training: all pass through the world origin, and their normals are the $k$-means centers of the viewing directions of the training cameras. At initialization, each primitive is assigned to the atlas best aligned with its estimated surface normal, among those whose $uv$ plane it lies in front of, and keeps it for the whole optimization.

\noindent\textbf{Ray groups and primitives.}
Content at disparity $p$ lies on the plane $\mathbf{n}^\top\mathbf{y}=1/p$, and all rays crossing that plane at a common tangential point $(\xi,\eta)$ satisfy $(s,t)^\top=(1-p)(u,v)^\top+p(\xi,\eta)^\top$. LFP calls such a set a ray group and represents a scene by primitives $\mathcal{P}_i=\{\boldsymbol{\mu}_i,p_i,\Sigma_i,o_i,\mathbf{c}_i\}$, each condensing one group: $\boldsymbol{\mu}_i=(\mu_i^u,\mu_i^v,\mu_i^s,\mu_i^t)$ is the anchor ray of the group (the coordinates of each primitive are expressed in its assigned atlas), $p_i>0$ its disparity, $\Sigma_i$ a $2\times2$ covariance, $o_i$ an opacity and $\mathbf{c}_i$ a base radiance. All rays of the group pass through the point $\mathbf{P}_i$ at which the anchor ray meets the plane $\mathbf{n}^\top\mathbf{y}=1/p_i$. Since any ray of the group can serve as its anchor, LFP fixes $(\mu_i^u,\mu_i^v)$ at initialization, with the anchor initially along the atlas normal, so that $(\mu_i^s,\mu_i^t)$ and $p_i$ determine $\mathbf{P}_i$.

\noindent\textbf{Response and compositing.}
A query ray $\mathbf{x}$ departs from the group of primitive $i$ by the residual
\begin{equation}
\mathbf{r}_i=(s-\mu_i^s,\,t-\mu_i^t)^\top-(1-p_i)(u-\mu_i^u,\,v-\mu_i^v)^\top,
\label{eq:residual}
\end{equation}
which is $p_i$ times the offset between the query and the anchor ray on the plane $\mathbf{n}^\top\mathbf{y}=1/p_i$. It yields the response
\begin{equation}
G_i=\exp\!\Big(-\tfrac12\,\mathbf{r}_i^\top\bar{\Sigma}_i^{-1}\mathbf{r}_i\Big),\qquad \bar{\Sigma}_i=\Sigma_i+\rho_i^2\mathbf{I},
\label{eq:response}
\end{equation}
set to zero when $\mathbf{r}_i^\top\bar{\Sigma}_i^{-1}\mathbf{r}_i>25$ ($\ie 5\sigma$), where $\rho_i$ is half a pixel expressed in residual units and acts as an anti-aliasing prefilter. The contributions $\alpha_i=o_iG_i$ of the $M$ primitives along the ray are composited front to back,
{\small
\begin{equation}
C=\sum\nolimits_{i=1}^{M} T_i\,\alpha_i\,\tilde{\mathbf{c}}_i+T_{M+1}\,\mathbf{c}_{\mathrm{bg}},\quad T_i=\prod\nolimits_{j<i}(1-\alpha_j),
\label{eq:composite}
\end{equation}}
with primitives sorted by the depth of $\mathbf{P}_i$.

\noindent\textbf{View-dependent appearance.}
The radiance $\tilde{\mathbf{c}}_i$ augments $\mathbf{c}_i$ with $K=3$ ASG lobes~\cite{xu2013anisotropic}, evaluated for each query ray in the direction $\mathbf{h}_i=2(\mathbf{m}_i^\top\mathbf{d})\mathbf{m}_i-\mathbf{d}$, which mirrors the query direction $\mathbf{d}$ about the anchor-ray direction $\mathbf{m}_i$. Two lobes act inside the sigmoid and one outside it,
{\small
\begin{equation}
\begin{aligned}
\tilde{\mathbf{c}}_i=&\max\!\Big(\mathbf{0},\ \sigma\big(\mathbf{c}_i+\textstyle\sum_{k=1}^{2}\mathbf{g}_i^kA_i^k\big)+\mathbf{g}_i^3A_i^3\Big),\\
&A_i^k=\max(\mathbf{h}_i^\top\boldsymbol{\omega}_i^k,0)\,e^{-\|(\mathbf{B}_i^k)^\top\mathbf{h}_i\|^2},
\end{aligned}
\label{eq:asg}
\end{equation}}
with amplitudes $\mathbf{g}_i^k$, axes $\boldsymbol{\omega}_i^k$ and bandwidths $\mathbf{B}_i^k$. The lobes make the radiance direction-dependent, whereas the contribution $\alpha_i$ depends on the query only through its residual $\mathbf{r}_i$: LFP has no explicit angular modulation of the contribution.

\section{Method}
\label{sec:method}
LFP V2 keeps the primitives, response and compositing of the original LFP and changes two aspects of each primitive: its ray-space parameterization, through a learnable local chart, and the dependence of its contribution on the query direction, through an angular window.

\subsection{Learnable Local Charts}
\label{sec:chart}

\begin{figure*}[t]
  \centering
  \includegraphics[width=\linewidth]{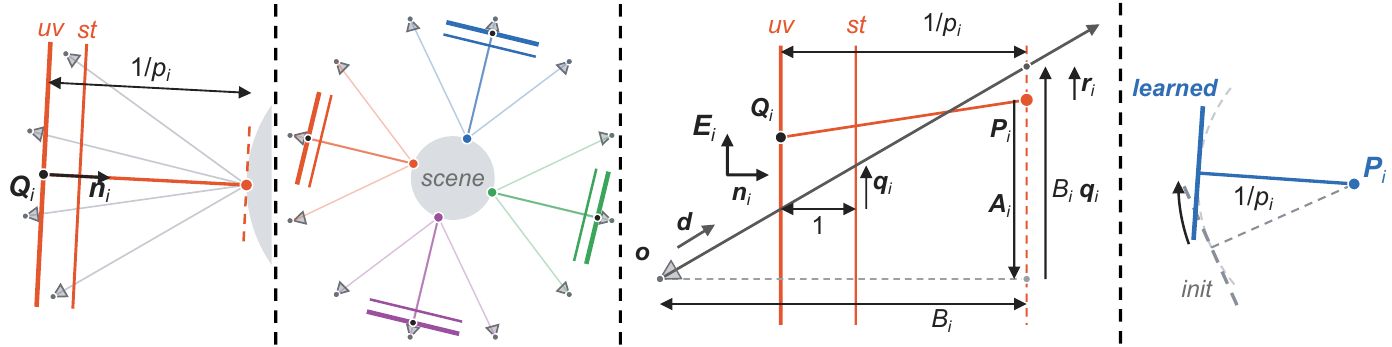}
  \par\vspace{-2mm}
    \noindent
    \makebox[0.96\textwidth][c]{%
    \begin{minipage}[t]{0.15\textwidth}
        \hspace*{0.3\textwidth}\footnotesize (a) One chart
    \end{minipage}%
    \begin{minipage}[t]{0.24\textwidth}
        \centering
        \hspace*{0.47\textwidth}\footnotesize (b) A 360$^\circ$ capture
    \end{minipage}%
    \begin{minipage}[t]{0.38\textwidth}
        \centering
        \hspace*{0.27\textwidth}\footnotesize (c) Query coordinates and residual
    \end{minipage}%
    \begin{minipage}[t]{0.2\textwidth}
        \centering
        \hspace*{0.2\textwidth}\footnotesize (d) During training
    \end{minipage}%
    }
    \vspace{-0.1cm}
  \caption{\textbf{Local charts.} (a), (b), (d) Top views; (c) side view.
(a)~The normal $\mathbf{n}_i$ averages the observing directions, and the $uv$ plane lies at their mean depth $1/p_i$; $\mathbf{Q}_i$ is where the anchor ray intersects it.
(b)~Charts initialized from different primitives' observers have different orientations.
(c)~The query ray has a slope \(\mathbf q_i\) relative to the direction \(\mathbf n_i\). At the plane through \(\mathbf P_i\) perpendicular to \(\mathbf n_i\), its offset from \(\mathbf P_i\) is \(\mathbf r_i=\mathbf A_i+B_i\mathbf q_i\). Here, \(\mathbf A_i\) is the signed offset between \(\mathbf P_i\) and the ray from \(\mathbf o\) parallel to \(\mathbf n_i\), and \(B_i\) is the distance from \(\mathbf o\) to this plane.
(d)~During training, the chart rotates about $\mathbf{P}_i$, maintaining its normal distance $1/p_i$ from the $uv$ plane.}
  \label{fig:chartplace}
  \vspace{-0.5cm}
\end{figure*}

\noindent\textbf{Chart.}
Instead of assigning each primitive to one of a few shared atlases, LFP V2 equips every primitive $i$ with its own ray-space coordinate system, defined by a learnable local chart. As shown in Fig.~\ref{fig:chartplace} (a), the chart is defined by a unit normal $\mathbf{n}_i$ and an origin $\mathbf{Q}_i$. The $uv$ plane passes through $\mathbf{Q}_i$ perpendicular to $\mathbf{n}_i$, and the $st$ plane lies one unit further along $\mathbf{n}_i$. In-plane coordinates are measured relative to $\mathbf{Q}_i$ along a tangent basis $\mathbf{E}_i=[\mathbf{e}_{1,i},\mathbf{e}_{2,i}]$ completed from $\mathbf{n}_i$~\cite{frisvad2012building}. Thus, each primitive is parameterized in its own coordinate system, with its ray group determined by the $st$ coordinates $\boldsymbol{\mu}_i^{st}$ of the anchor ray and the disparity $p_i$ (the anchor passes through the chart origin \(\mathbf Q_i\) on the \(uv\) plane, fixing its \(uv\) coordinates at zero as in LFP).

Each chart is initialized from the cameras observing its primitive (Fig.~\ref{fig:chartplace} (b)). For a primitive initialized from an SfM point $\mathbf{y}$~\cite{snavely2006photo}, where $\mathbf{y}$ is expressed in world coordinates, we set $\mathbf{n}_i$ to the average unit direction from the observing cameras to $\mathbf{y}$ and $1/p_i$ to their mean observation depth along $\mathbf{n}_i$. We then set $\mathbf{Q}_i=\mathbf{y}-\mathbf{n}_i/p_i$, placing the $uv$ plane at a distance $1/p_i$ from $\mathbf{y}$ along $-\mathbf{n}_i$. For points without SfM observations, as in random initialization on synthetic scenes, $\mathbf{n}_i$ and $p_i$ are initialized from a randomly selected camera whose field of view contains the point, since averaging over all such cameras would give nearly the same orientation to every chart.

\noindent\textbf{Query coordinates.}
To evaluate the response of primitive $i$ to a query $\mathbf{o}+\lambda\mathbf{d}$, we describe the query in the primitive's chart by the camera center $\mathbf{o}$ and the slope $\mathbf{q}_i$, computed as,
{\small
\begin{equation}
\mathbf{q}_i=\frac{\mathbf{E}_i^\top\mathbf{d}}{\mathbf{n}_i^\top\mathbf{d}},
\label{eq:slope}
\end{equation}}
\ie the in-plane displacement of the ray per unit advance along $\mathbf{n}_i$, whose magnitude is the tangent of the angle between the ray and $\mathbf{n}_i$ (Fig.~\ref{fig:chartplace} (c)). Substituting Eq.~\eqref{eq:twoplane} into Eq.~\eqref{eq:residual} shows that the residual is affine in the slope:
{\small
\begin{equation}
\begin{aligned}
&\mathbf{r}_i=\mathbf{A}_i+B_i\mathbf{q}_i, \qquad \text{s.t.}\\
\mathbf{A}_i=p_i\mathbf{E}_i^\top(\mathbf{o}-&\mathbf{Q}_i)-\boldsymbol{\mu}_i^{st},~~
B_i=1-p_i\mathbf{n}_i^\top(\mathbf{o}-\mathbf{Q}_i).
\end{aligned}
\label{eq:chart_residual}
\end{equation}}
As illustrated in Fig.~\ref{fig:chartplace} (c), on the plane of $\mathbf{P}_i$ that is perpendicular to \(\mathbf n_i\), $\mathbf{A}_i$ is the signed offset from $\mathbf{P}_i$ to the point where the line from $\mathbf{o}$ along $\mathbf{n}_i$ meets this plane, $B_i$ is the signed normal distance from $\mathbf{o}$ to this plane, both in units of $1/p_i$, and $B_i\mathbf{q}_i$ is the drift the query accumulates over this distance.
In implementation, we handle two specific degenerate cases. First, as a ray approaches parallelism with the chart plane, its slope grows without bound. We therefore clamp \(|\mathbf n_i^\top\mathbf d|\) to a minimum of \(10^{-6}\) to ensure stable slope computation. These rays are then suppressed by the \(5\sigma\) cutoff or the angular window. Second, when both \(\mathbf A_i\) and \(B_i\) are close to zero, the camera center lies near the primitive's \(5\sigma\) support region. In this case, \(\mathbf r_i\) remains small over a wide range of ray slopes, potentially causing the primitive to cover an excessively large image region. We therefore skip rendering this primitive in such views (see \hyperref[eq:support]{the supplementary material} for details).

\begin{table*}[t]
\centering
\caption{Average NVS results. All rows but LFP V2 are those of LFP~\cite{chen2026light}: numbers are cited from \cite{kulhanek2026nerfbaselines}, except 3DGS, 3DCS and Mip-NeRF 360 on Tanks and Temples, which were run on our device. FPS and memory are measured on our device for every method.}
\vspace{-0.2cm}
\label{tab:nvs}
\scalebox{0.9}{%
\begin{tabular}{clccccccccccc}
\toprule
& & \multicolumn{5}{c}{Mip-NeRF 360 (9 scenes)} & \multicolumn{5}{c}{Tanks and Temples (21 scenes)} \\
\cmidrule(lr){3-7}\cmidrule(lr){8-12}
& Method & PSNR $\uparrow$ & SSIM $\uparrow$ & LPIPS $\downarrow$ & FPS & Mem & PSNR $\uparrow$ & SSIM $\uparrow$ & LPIPS $\downarrow$ & FPS & Mem \\
\midrule
\multirow{3}{*}{\rotatebox{90}{NeRF}}
& Instant NGP~\cite{muller2022instant} & 25.51 & 0.684 & 0.398 & 1.33 & 38.1MB & 21.62 & 0.712 & 0.340 & 1.62 & 39.3MB \\
& NeRFStudio~\cite{tancik2023nerfstudio} & 26.39 & 0.731 & 0.343 & 1.72 & 68.4MB & 22.04 & 0.743 & 0.270 & 3.88 & 68.4MB \\
& M-NeRF 360~\cite{barron2022mip}  & \thd{27.68} & 0.792 & 0.272 & 0.12 & 34.4MB & 23.43 & 0.784 & 0.215 & 0.27 & 34.4MB \\
\midrule
\multirow{3}{*}{\rotatebox{90}{GS}}
& M-Splatting~\cite{yu2024mip} & 27.49 & \thd{0.815} & 0.258 & 149 & 782MB & 23.93 & \thd{0.833} & 0.166 & 203 & 452MB \\
& 3DGS~\cite{kerbl20233d}        & 27.45 & 0.814 & 0.257 & 166 & 789MB & 23.84 & 0.831 & 0.165 & 229 & 418MB \\
& 3DCS ~\cite{held20253d}      & 27.22 & 0.800 & \snd{0.244} & 39.1 & 670MB & \thd{24.26} & 0.828 & \snd{0.137} & 36.6 & 515MB \\
\midrule
\multirow{2}{*}{\rotatebox{90}{LFP}} & LFP~\cite{chen2026light}  & \snd{28.02} & \snd{0.820} & \thd{0.247} & 101 & 313MB & \snd{24.38} & \snd{0.835} & \thd{0.151} & 173 & 150MB \\
& LFP V2 & \fst{28.52} & \fst{0.835} & \fst{0.230} & 202 & 357MB & \fst{24.90} & \fst{0.849} & \fst{0.136} & 304 & 197MB \\
\bottomrule
\end{tabular}}
\vspace{-0.4cm}
\end{table*}

\noindent\textbf{Learning the chart.}
The normal $\mathbf{n}_i$ is obtained by normalizing an unconstrained vector, which is optimized jointly with the other parameters (Fig.~\ref{fig:chartplace} (d)). After each update, the chart is rotated rigidly about $\mathbf{P}_i$: $\mathbf{Q}_i$ is moved so that $\mathbf{P}_i$ keeps its normal distance $1/p_i$ to the $uv$ plane, and the tangent basis, the anchor ray, the footprint orientation and the window center (Sec.~\ref{sec:angular}) rotate with the chart. The shared atlases of LFP correspond to a normal shared by all primitives of an atlas; whereas optimizing those shared normals does not help LFP~\cite{chen2026light}, a per-primitive chart receives gradients only from the queries of its own primitive and can adapt to the rays it represents.

\subsection{Learnable Angular Windows}
\label{sec:angular}

Each primitive carries a learnable angular window that scales its contribution according to the slope $\mathbf{q}_i$ (Eq.~\eqref{eq:slope}):
\begin{equation}
W_i=\frac{1}{1+\|\mathbf{q}_i-\boldsymbol{\gamma}_i\|^2/\beta_i^2},\qquad
\alpha_i=o_i\,G_i\,W_i,
\label{eq:window}
\end{equation}
where the center $\boldsymbol{\gamma}_i$ and width $\beta_i$ are optimized jointly as other parameters, starting from $\boldsymbol{\gamma}_i=\mathbf{0}$, \ie a window centered on the chart axis $\mathbf{n}_i$. A primitive thus responds both to where a query ray passes, through $G_i$, and to the direction from which it comes, through $W_i$. Unlike a Gaussian, this Cauchy profile decays polynomially rather than exponentially away from the center, so rays at large offsets keep a small contribution and gradient instead of being cut off. Since $\mathbf{q}_i$ is invariant to $\mathbf{d}\mapsto-\mathbf{d}$, the window treats both orientations of a line alike, and since $W_i\le1$, so the window only reduces contributions and leaves the existing footprint bounds, culling, and tile assignment unchanged.

\subsection{Training}
\label{sec:optim}

In all experiments, the objective is the same as that in~\cite{chen2026light}:
\begin{equation}
\mathcal{L}=(1-\lambda_{\mathrm{d}})\,\mathcal{L}_{1}
+\lambda_{\mathrm{d}}\,\mathcal{L}_{\text{D-SSIM}}
+\lambda_{\mathrm{g}}\lVert\mathbf{g}\rVert^{2},
\label{eq:loss}
\end{equation}
where the last term regularizes the amplitude of the additive ASG lobe in Eq.~\eqref{eq:asg}. We set $\lambda_d=0.05$ and $\lambda_g=0.005$, and follow LFP's densification strategy and training schedule. Each cloned or split child inherits its parent's chart normal, anchor-ray direction, and angular window. For panoramic scenes, we use fixed, scene-independent adjustments to initialization and densification to accommodate the inside-out capture geometry; details are provided in \hyperref[sec:pano]{the supplementary material}. For efficiency, we evaluate $\tilde{\mathbf{c}}_i$ in Eq.~\eqref{eq:asg} once per primitive and view, using the viewing direction from the camera center to $\mathbf{P}_i$, rather than once per pixel as in LFP. This follows the view-direction evaluation strategy used by 3DGS for spherical harmonics~\cite{kerbl20233d}.

%% file: sec/5_exp.tex
\section{Experiments}
\label{sec:exp}

\paragraph{Datasets and Implementation.}
We evaluate LFP V2 on the three camera models it supports: pinhole NVS on the 9 Mip-NeRF 360 scenes~\cite{barron2022mip} and the 21 Tanks and Temples scenes~\cite{knapitsch2017tanks}, following the protocol of \cite{kulhanek2026nerfbaselines}; fisheye NVS on the 6 ScanNet++ scenes~\cite{yeshwanth2023scannet++} selected by \cite{liao2024fisheye}; and panoramic NVS on the 11 OmniBlender and 12 Ricoh360 scenes of \cite{choi2023egonerf}, following ODGS~\cite{lee2024odgs}. We also repeat the remaining setups of LFP~\cite{chen2026light}: multi-scale anti-aliasing under the single-scale training and multi-scale testing protocol of \cite{yu2024mip}, with zoom-in on the 9 Mip-NeRF 360 scenes and zoom-out on the 8 synthetic scenes of \cite{mildenhall2021nerf}; defocus deblurring on the 10 real defocus scenes of Deblur-NeRF~\cite{ma2022deblur}; and transparent-object reconstruction on the 4 glass and liquid scenes of \cite{bemana2022eikonal}. Section~\ref{sec:aa} describes the zoom-out protocol for the synthetic scenes.

LFP V2 is built on the implementation of LFP, and a single CUDA rasterizer serves the three camera models and every setup. The weights of Eq.~\eqref{eq:loss} are the same in every experiment. Each scene trains for 30k iterations and is evaluated at the last one, except in the defocus setup, which trains for 20k as in LFP. Within a setup no setting is tuned per scene, and every setup is initialized from COLMAP points unless otherwise mentioned. Each scene is trained once, and all experiments run on a single H100 GPU.

\input{sec/qualitative}

\subsection{Different Camera Types}
\label{sec:exp-nvs}

\noindent\textbf{Pinhole cameras.}
Tab.~\ref{tab:nvs} adds LFP V2 to the comparison reported in LFP~\cite{chen2026light}, with results for all other methods taken from prior works~\cite{chen2026light,kulhanek2026nerfbaselines}. LFP V2 consistently improves over LFP on every scene of both datasets across all three metrics, achieving the best results on both datasets, although its LPIPS advantage over 3DCS on Tanks and Temples~\cite{knapitsch2017tanks} is marginal. In terms of efficiency, LFP V2 achieves 202 FPS on~\cite{barron2022mip}, compared with 101 FPS for LFP and 166 FPS for 3DGS on the same device. A similar speedup is observed on~\cite{knapitsch2017tanks}. These improvements in efficiency come from additional optimizations introduced in LFP V2 (details are in \hyperref[sec:speed]{the supplementary material}).

The quality improvements are supported by the two per-primitive adaptations. The local charts provide a more suitable ray-space parameterization for each primitive's observing views, while the angular windows adapt its compositing contribution to the query direction, favoring views near the preferred direction while retaining contributions at larger angular offsets. Visual comparisons in Fig.~\ref{fig:qualitative} (a) further illustrate finer details and fewer artifacts than LFP, while remaining competitive with recent baselines.

\begin{table}[t]
\centering
\caption{Fisheye NVS results on ScanNet++~\cite{yeshwanth2023scannet++}.}
\vspace{-0.2cm}
\label{tab:fisheye}
\setlength{\tabcolsep}{4pt}
\resizebox{0.9\linewidth}{!}{%
\begin{tabular}{clccc}
\toprule
& Method & PSNR $\uparrow$ & SSIM $\uparrow$ & LPIPS $\downarrow$ \\
\midrule
\multirow{4}{*}{\rotatebox{90}{NeRF}}
& Instant NGP~\cite{muller2022instant} & 26.53 & 0.847 & 0.273 \\
& M-NeRF 360~\cite{barron2022mip}  & 27.54 & 0.878 & 0.192 \\
& Zip-NeRF~\cite{barron2023zip}    & \snd{28.64} & \thd{0.892} & \thd{0.153} \\
\midrule
\multirow{3}{*}{\rotatebox{90}{GS}}
& 3DGS~\cite{kerbl20233d}        & 23.70 & 0.805 & 0.178 \\
& FisheyeGS~\cite{liao2024fisheye}   & 28.14 & \snd{0.894} & \snd{0.152} \\
& 3DGUT~\cite{wu20253dgut}       & 28.47 & \thd{0.892} & 0.169 \\
\midrule
\multirow{2}{*}{\rotatebox{90}{LFP}}
& LFP~\cite{chen2026light}         & \thd{28.52} & 0.889 & 0.167 \\
& LFP V2      & \fst{28.96} & \fst{0.896} & \fst{0.145} \\
\bottomrule
\end{tabular}}
\vspace{-0.5cm}
\end{table}

\noindent\textbf{Fisheye cameras.}
Tab.~\ref{tab:fisheye} extends the comparison in LFP~\cite{chen2026light} with LFP V2 and Zip-NeRF~\cite{barron2023zip}. LFP V2 improves over LFP and achieves the best results in all three metrics, outperforming Zip-NeRF as well as Fisheye-GS~\cite{liao2024fisheye} and 3DGUT~\cite{wu20253dgut}, two fisheye-capable splatting methods.
Since the fisheye model only determines how pixels are mapped to rays, LFP V2 uses the same primitive representation and rendering pipeline as for pinhole cameras, without approximating primitive projections onto the distorted image plane, and its local charts and angular windows carry over unchanged. Visual comparisons in Fig.~\ref{fig:qualitative}(b) further illustrate this advantage: LFP V2 preserves the shape of a looped copper cable near the image border and the continuity of thin cables on a desk, whereas competing methods distort, break, or miss these structures.

\begin{table}[t]
\centering
\caption{Panoramic NVS on OmniBlender and Ricoh360~\cite{choi2023egonerf}. Results marked with $^{\dagger}$ are from~\cite{lee2024odgs}; others are run on our device.}
\vspace{-0.2cm}
\label{tab:pano}
\setlength{\tabcolsep}{3pt}
\resizebox{\linewidth}{!}{%
\begin{tabular}{clcccccc}
\toprule
& & \multicolumn{3}{c}{OmniBlender (11 scenes)} & \multicolumn{3}{c}{Ricoh360 (12 scenes)} \\
\cmidrule(lr){3-5}\cmidrule(lr){6-8}
& Method & PSNR $\uparrow$ & SSIM $\uparrow$ & LPIPS $\downarrow$ & PSNR $\uparrow$ & SSIM $\uparrow$ & LPIPS $\downarrow$ \\
\midrule
\multirow{3}{*}{\rotatebox{90}{NeRF}}
& NeRF (P)$^{\dagger}$~\cite{mildenhall2021nerf} & 20.04 & 0.609 & 0.495 & 16.16 & 0.562 & 0.572 \\
& TensoRF$^{\dagger}$~\cite{chen2022tensorf}  & 26.08 & 0.742 & 0.317 & 23.97 & 0.694 & 0.465 \\
& EgoNeRF$^{\dagger}$~\cite{choi2023egonerf}  & 30.89 & 0.893 & 0.126 & 25.49 & 0.774 & 0.282 \\
\midrule
\multirow{4}{*}{\rotatebox{90}{GS}}
& 3DGS (P)$^{\dagger}$~\cite{kerbl20233d} & 29.36 & 0.877 & 0.140 & 25.12 & 0.793 & 0.240 \\
& ODGS$^{\dagger}$~\cite{lee2024odgs}     & 33.05 & 0.923 & \fst{0.034} & 25.44 & 0.826 & 0.131 \\
& OmniGS~\cite{li2025omnigs}   & \thd{33.20} & \thd{0.924} & 0.056 & {26.49} & {0.845} & {0.117} \\
& SPaGS~\cite{li2025spags}    & \snd{33.56} & \snd{0.927} & {0.050} & \thd{26.67} & \thd{0.852} & \thd{0.104} \\
\midrule
\multirow{2}{*}{\rotatebox{90}{LFP}}
& LFP      & 33.08 & 0.922 & \thd{0.045} & \snd{27.18} & \snd{0.853} & \snd{0.101} \\
& LFP V2   & \fst{34.16} & \fst{0.930} & \snd{0.036} & \fst{27.27} & \fst{0.856} & \fst{0.092} \\
\bottomrule
\end{tabular}}
\vspace{-0.7cm}
\end{table}

\begin{table*}[t]
\centering
\small
\caption{Multi-scale rendering. A scene is trained once, at $n{=}1$, and rendered at four scales: zoom-in renders at $n\times$ the training resolution on Mip-NeRF 360~\cite{barron2022mip}, zoom-out at $1/n\times$ on~\cite{mildenhall2021nerf}. All rows but LFP and LFP V2 are cited from~\cite{yu2024mip}, whose protocol we follow.}
\vspace{-0.2cm}
\label{tab:aa}
\setlength{\tabcolsep}{2.5pt}
\resizebox{\linewidth}{!}{%
\begin{tabular}{ll|*{5}{c}|*{5}{c}|*{5}{c}}
\toprule
& & \multicolumn{5}{c|}{PSNR $\uparrow$} & \multicolumn{5}{c|}{SSIM $\uparrow$} & \multicolumn{5}{c}{LPIPS $\downarrow$} \\
& Method
& $n{=}1$ & $n{=}2$ & $n{=}4$ & $n{=}8$ & Avg.
& $n{=}1$ & $n{=}2$ & $n{=}4$ & $n{=}8$ & Avg.
& $n{=}1$ & $n{=}2$ & $n{=}4$ & $n{=}8$ & Avg. \\
\midrule
\multirow{4}{*}{\rotatebox[origin=c]{90}{Zoom-in}}
& 3DGS + EWA~\cite{kerbl20233d}    & 29.30 & 25.90 & 23.70 & 22.81 & 25.43 & 0.880 & 0.775 & 0.667 & 0.643 & 0.741 & 0.114 & 0.236 & 0.369 & 0.449 & 0.292 \\
& Mip-Splatting~\cite{yu2024mip} & 29.39 & 27.39 & 26.47 & \snd{26.22} & 27.37 & \snd{0.884} & \snd{0.808} & \fst{0.754} & \snd{0.765} & \snd{0.803} & 0.108 & \snd{0.205} & \fst{0.305} & \fst{0.392} & \snd{0.252} \\
& LFP~\cite{chen2026light}           & \snd{29.75} & \snd{27.44} & \snd{26.48} & 26.19 & \snd{27.47} & 0.879 & 0.794 & 0.737 & 0.753 & 0.791 & \snd{0.100} & 0.213 & 0.321 & 0.409 & 0.261 \\
& LFP V2        & \fst{30.58} & \fst{28.01} & \fst{26.95} & \fst{26.62} & \fst{28.04} & \fst{0.896} & \fst{0.813} & \fst{0.754} & \fst{0.766} & \fst{0.807} & \fst{0.083} & \fst{0.194} & \fst{0.305} & \snd{0.401} & \fst{0.246} \\
\midrule
\multirow{4}{*}{\rotatebox[origin=c]{90}{Zoom-out}}
& 3DGS + EWA~\cite{kerbl20233d}    & \snd{33.51} & 31.66 & 27.82 & 24.63 & 29.40 & \snd{0.969} & 0.971 & 0.959 & 0.940 & 0.960 & 0.031 & 0.024 & 0.033 & 0.047 & 0.034 \\
& Mip-Splatting~\cite{yu2024mip} & 33.36 & \snd{34.00} & 31.85 & 28.67 & \snd{31.97} & \snd{0.969} & \snd{0.977} & \snd{0.978} & \snd{0.973} & \snd{0.974} & 0.031 & \snd{0.019} & \fst{0.019} & \snd{0.026} & \snd{0.024} \\
& LFP~\cite{chen2026light}            & 32.76 & 33.55 & \snd{32.07} & \snd{29.29} & 31.92 & 0.966 & 0.974 & 0.976 & 0.972 & 0.972 & 0.035 & 0.022 & 0.023 & 0.030 & 0.028 \\
& LFP V2        & \fst{34.35} & \fst{35.00} & \fst{32.93} & \fst{29.90} & \fst{33.05} & \fst{0.973} & \fst{0.979} & \fst{0.980} & \fst{0.975} & \fst{0.977} & \fst{0.026} & \fst{0.017} & \fst{0.019} & \fst{0.025} & \fst{0.022} \\
\bottomrule
\end{tabular}}
\vspace{-0.5cm}
\end{table*}

\noindent\textbf{Panoramic cameras.}
Table \ref{tab:pano} expands upon the baseline comparison in ODGS \cite{lee2024odgs}. The \(\dag \)-marked rows, (\ie TensoRF \cite{chen2022tensorf}, EgoNeRF \cite{choi2023egonerf}, and cube-map trained NeRF/3DGS (P)) are cited directly from\cite{lee2024odgs}. We add OmniGS~\cite{li2025omnigs} and SPaGS~\cite{li2025spags}, run with their released code. LFP V2 is best in every column except LPIPS on OmniBlender, where it is second to ODGS.
An equirectangular panorama covers the whole sphere of viewing directions, so it cannot be rendered by projecting all primitives onto a single image plane. Gaussian-based methods therefore use camera-specific renderers: ODGS projects Gaussians onto tangent planes, OmniGS rasterizes them directly on the equirectangular image, and SPaGS casts rays on the sphere. LFP V2 keeps one renderer for all three camera models. Since it evaluates primitives along pixel rays, only ray generation, prefiltering, visibility, sorting, and tiling depend on the camera, while primitive evaluation and compositing stay the same. In Fig.~\ref{fig:qualitative} (c), LFP V2 keeps the shape and color of the blue LED lamp in the first panorama and of the light strips under the bridge in the second, whereas the other methods shift their color, blur them, or lose them.

\subsection{Other experiments}
\label{sec:exp-other}
We also evaluate LFP V2 on the remaining setups of LFP~\cite{chen2026light}, following its protocols and baselines. Visual examples are provided in \hyperref[sec:apps]{the supplementary material}.

\noindent\textbf{Multi-scale anti-aliasing.}
A scene is trained at one resolution and rendered at $n\in\{1,2,4,8\}$ times that resolution for zoom-in and at $1/n$ of it for zoom-out. Tab.~\ref{tab:aa} extends the comparison in LFP with LFP V2. LFP V2 achieves the best average results across all three metrics in both directions, and is best or tied for best at every scale, except for LPIPS at the largest zoom-in, where Mip-Splatting~\cite{yu2024mip} is slightly better.
As in LFP, the same trained scene serves every output resolution: the footprint and the rescaled opacity of each primitive are set at render time from the half-pixel width of the target pixels, without retraining and without the two filters of Mip-Splatting.

\begin{table}[t]
\centering
\begin{minipage}[t]{0.45\linewidth}
\centering
\caption{Defocus NVS results on \cite{ma2022deblur}.}
\vspace{-0.2cm}
\label{tab:dof}
\setlength{\tabcolsep}{3pt}
\resizebox{\linewidth}{!}{%
\begin{tabular}{clcc}
\toprule
& Method & PSNR $\uparrow$ & SSIM $\uparrow$ \\
\midrule
\multirow{3}{*}{\rotatebox{90}{General}}
& \cite{kerbl20233d}        & 20.00 & 0.593 \\
& \cite{kerbl20233d}+deblur & 21.78 & 0.667 \\
& \cite{mildenhall2021nerf}        & 22.40 & 0.667 \\
\midrule
\multirow{3}{*}{\rotatebox{90}{Specific}}
& \cite{wang2025dof}      & \fst{23.48} & \fst{0.742} \\
& \cite{ma2022deblur} & \thd{23.40} & 0.716 \\
& \cite{lee2024sharp}  & 22.82 & 0.694 \\
\midrule
& \cite{chen2026light}        & 23.33 & \thd{0.728} \\
& LFP V2      & \snd{23.43} & \snd{0.730} \\
\bottomrule
\end{tabular}}
\end{minipage}\hfill
\begin{minipage}[t]{0.52\linewidth}
\centering
\caption{Transparent object NVS results on \cite{bemana2022eikonal}.}
\vspace{-0.2cm}
\label{tab:transparent}
\setlength{\tabcolsep}{3pt}
\resizebox{\linewidth}{!}{%
\begin{tabular}{clccc}
\toprule
& Method & PSNR $\uparrow$ & SSIM $\uparrow$ & LPIPS $\downarrow$ \\
\midrule
\multirow{3}{*}{\rotatebox{90}{General}}
& \cite{mildenhall2021nerf}          & 22.05 & 0.689 & 0.285 \\
& \cite{yu2024mip} & 22.93 & 0.819 & 0.097 \\
& \cite{kerbl20233d}          & 23.26 & \thd{0.830} & \thd{0.090} \\
\midrule
\multirow{3}{*}{\rotatebox{90}{Specific}}
& \cite{bemana2022eikonal} & 21.54 & 0.700 & 0.258 \\
& \cite{moenne20243d}          & 22.83 & 0.812 & 0.107 \\
& \cite{shi2026rt}   & \thd{23.37} & 0.827 & 0.091 \\
\midrule
& \cite{chen2026light}            & \snd{23.66} & \snd{0.831} & \snd{0.084} \\
& LFP V2         & \fst{23.90} & \fst{0.834} & \fst{0.081} \\
\bottomrule
\end{tabular}}
\end{minipage}
\vspace{-0.5cm}
\end{table}

\noindent\textbf{Defocus deblurring.}
The training images are captured with a wide aperture, while the held-out views are sharp. Tab.~\ref{tab:dof} extends the comparison to defocus deblurring. LFP V2 ranks second on both PSNR and SSIM, close behind DOF-GS~\cite{wang2025dof} and ahead of the other defocus-specific methods.
As in LFP, defocus is modeled by an aperture term that is applied when rendering the training views and dropped at test time, with only two scalars per training image, aperture and focal distance, optimized jointly with the scene. DOF-GS instead carries the blur of each primitive through its projection, which keeps it slightly ahead in this setting.

\noindent\textbf{Transparent objects.}
Tab.~\ref{tab:transparent} extends the comparison to refractive NVS. LFP V2 achieves the best results in all metrics, outperforming general methods and those designed for refraction: RT-Splatting~\cite{shi2026rt} and 3DGRT~\cite{moenne20243d}, which trace the bent rays through the Gaussians, and the eikonal formulation~\cite{bemana2022eikonal}, which recovers the index of refraction.
Although a refractive interface bends rays reaching the camera, these rays still carry coherent radiance across views, so a group of them is defined and rendered like any other. LFP V2, like LFP, therefore adds no component for refraction.

Across these three setups, LFP V2 improves over LFP on every reported metric. None of them needs a component of its own: the local charts and angular windows act on primitives, independently of how the rays are formed, and therefore carry over unchanged.

\input{sec/figablation}

\subsection{Ablations}
\label{sec:exp-ablation}
Tab.~\ref{tab:ablation} ablates the two components of LFP V2 separately on Mip-NeRF 360. Each variant changes one setting of LFP V2 and keeps everything else.

\noindent\textbf{Effectiveness of learnable charts.}
A primitive's chart defines the two-plane parameterization used to represent its footprint and measure query-ray slopes. We compare LFP V2 with three variants: (i) fixed local charts initialized from observing cameras, (ii) learnable local charts initialized from the LFP atlas assigned to each primitive, and (iii) the original 16 shared atlases of LFP. All three perform worse than LFP V2 across all metrics. As shown in Fig.~\ref{fig:ablation} (a), the twig and ivy leaves preserved by LFP V2 become dashed in (i), smeared in (ii), and fragmented in (iii).
Variant (iii) performs worst and requires the most primitives. Its atlas orientations follow the global camera distribution rather than individual primitives, so some relevant rays run nearly parallel to the atlas planes, producing large and unstable ray slopes. Variant (i) keeps the chart at the mean observing direction and cannot adapt it to views far from that direction. The comparisons demonstrate the benefits of both learning and observation-based initialization: learning the chart normal improves both initializations, while observation-based initialization improves both fixed and learnable charts. LFP V2 also requires the fewest primitives, showing that its improvements do not come from a larger model.

\begin{table}[t]
\centering
\caption{Effectiveness of the two designs in LFP V2. Experiments are conducted on~\cite{barron2022mip}. Variants (i)--(vi) each change one setting of LFP V2. \#Prim.: mean number of primitives, in millions.}
\vspace{-0.2cm}
\label{tab:ablation}
\setlength{\tabcolsep}{6pt}
\resizebox{\linewidth}{!}{%
\begin{tabular}{lcccc}
\toprule
Variant & PSNR $\uparrow$ & SSIM $\uparrow$ & LPIPS $\downarrow$ & \#Prim. \\
\midrule
\multicolumn{5}{c}{(a) \emph{Effectiveness of learnable charts}} \\
\midrule
(i) fixed chart           & 28.29 & 0.827 & 0.241 & 1.75 \\
(ii) atlas-initialized learnable charts  & 28.29 & 0.830 & 0.232 & 2.05 \\
(iii) 16 shared atlases   & 28.01 & 0.819 & 0.248 & 2.07 \\
\midrule
\multicolumn{5}{c}{(b) \emph{Effectiveness of angular windows}} \\
\midrule
(iv) no window            & 28.39 & 0.832 & 0.235 & 1.49 \\
(v) fixed window          & 28.46 & 0.834 & 0.231 & 1.73 \\
(vi) Gaussian window      & 28.48 & \textbf{0.835} & 0.231 & 1.66 \\
\midrule \midrule
LFP V2                    & \textbf{28.52} & \textbf{0.835} & \textbf{0.230} & 1.67 \\
\bottomrule
\end{tabular}}
\vspace{-0.5cm}
\end{table}

\noindent\textbf{Effectiveness of angular windows.}
The window lets a primitive fade as the query ray turns away from the direction in which the primitive was recorded. We compare LFP V2 with three variants: (iv) removes the window ($W_i=1$), (v) keeps it at its initial aperture and centre, and (vi) replaces the Cauchy falloff with a Gaussian one. Variant (iv) costs the most, (v) less, and (vi) the least, within the scatter between runs. As shown in Fig.~\ref{fig:ablation} (b), the wire of the dish rack appears once in GT and in LFP V2, whereas each variant adds a ghost copy beside it. Without the window (iv), a primitive keeps its full weight for every query direction, so observations recorded from different directions are blended. A fixed window (v) cannot adjust its width or shift its center away from the chart normal. A Gaussian window (vi) decays exponentially: for rays far from the record direction, its weight soon falls below the compositing threshold, and the primitive is removed from both rendering and training. The polynomial tail of the Cauchy window keeps a small contribution and a gradient there, which is why we use it.

%% file: sec/qualitative.tex
%
%
%
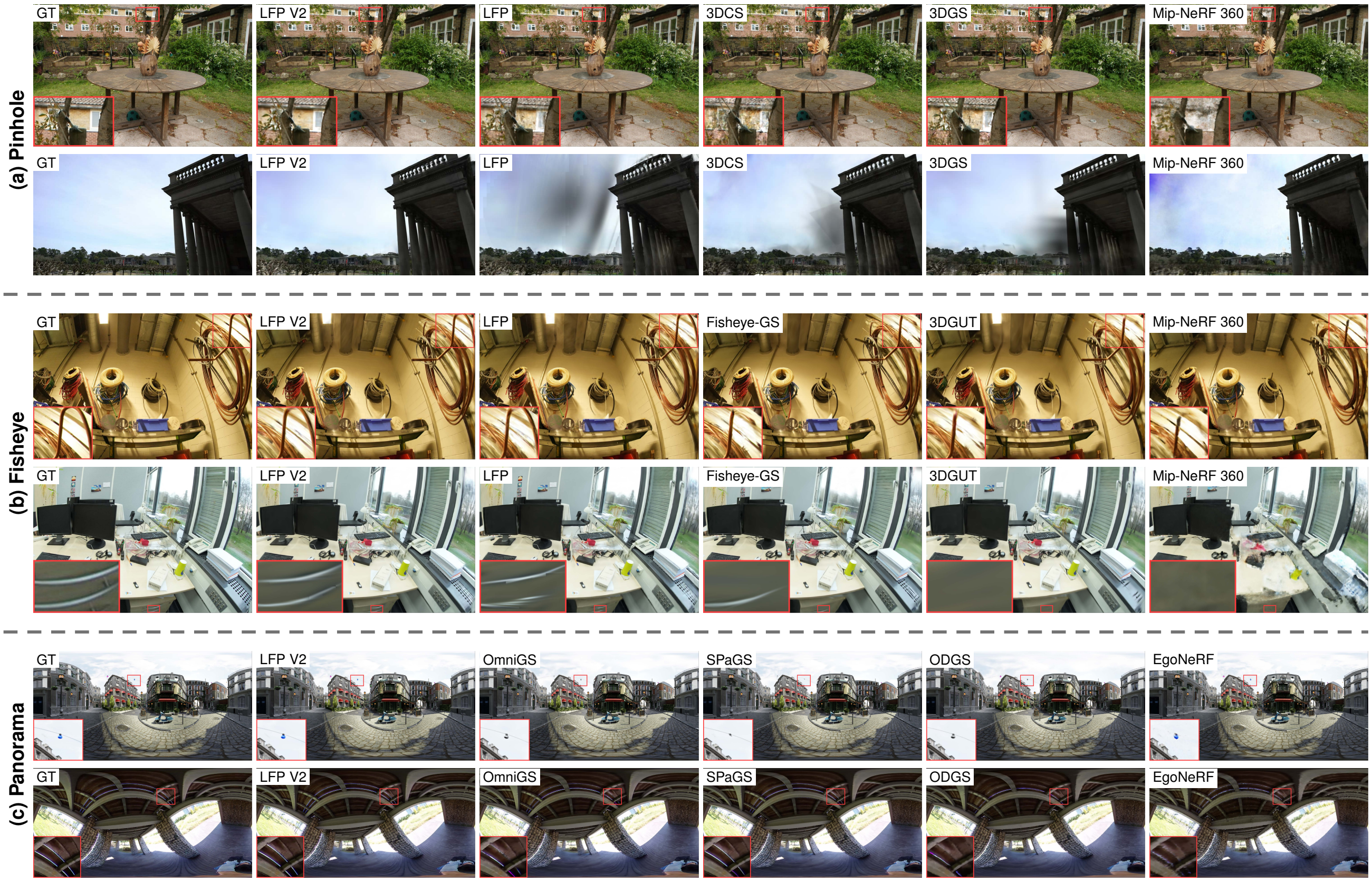
\begin{figure*}[t]
\centering
%
\providecommand{\FIGROOT}{sec/figure}
%
\def\FIGSCALE{0.98}              
\def\VLABFONT{\scriptsize\sffamily\bfseries}   
\pgfmathsetmacro{\LABW}{0.022}   
\pgfmathsetmacro{\GAP} {0.0035}  
\pgfmathsetmacro{\VGAP}{0.006}   
\pgfmathsetmacro{\BGAP}{0.028}   
%
\pgfmathsetmacro{\ARgarden}{1.544}   
\pgfmathsetmacro{\ARtemple}{1.805}   
\pgfmathsetmacro{\ARfish}  {1.500}   
\pgfmathsetmacro{\ARpano}  {2.000}   
%
\pgfmathsetmacro{\WSIX}{(1-\LABW-5*\GAP)/6}          
\pgfmathsetmacro{\HGAR}{\WSIX/\ARgarden}
\pgfmathsetmacro{\HTEM}{\WSIX/\ARtemple}
\pgfmathsetmacro{\HFSH}{\WSIX/\ARfish}
\pgfmathsetmacro{\HPAN}{\WSIX/\ARpano}
\pgfmathsetmacro{\WSIXP}{\WSIX*\FIGSCALE}
%
\def\qrow#1#2#3#4#5{%
  \foreach \f/\l [count=\i from 0] in {#5}{%
    \pgfmathsetmacro{\xx}{\LABW+\i*(#2+\GAP)}%
    \node[img] (Q) at (\xx,#1) {\includegraphics[width=#3\textwidth]{\FIGROOT/#4/\f}};%
    \node[mlab] at (Q.north west) {\l};%
  }}
\begin{tikzpicture}[x={\FIGSCALE\textwidth},y={\FIGSCALE\textwidth},
    img/.style   ={anchor=north west,inner sep=0pt,outer sep=0pt},
    mlab/.style  ={anchor=north west,inner sep=1.1pt,outer sep=0pt,
                   fill=white,font=\tiny\sffamily,text=black},
    vlab/.style  ={rotate=90,anchor=center,font=\VLABFONT},
    sep/.style   ={line width=1.1pt,dash pattern=on 5pt off 3.5pt,black!55}]

\pgfmathsetmacro{\ya}{0}
\qrow{\ya}{\WSIX}{\WSIXP}{nvs/fig1}{gt/GT, lfpv2/LFP V2, lfp/LFP, 3dcs/3DCS, 3dgs/3DGS, mnerf360/Mip-NeRF 360}
\pgfmathsetmacro{\yab}{\ya-\HGAR-\VGAP}
\qrow{\yab}{\WSIX}{\WSIXP}{nvs/fig2}{gt/GT, lfpv2/LFP V2, lfp/LFP, 3dcs/3DCS, 3dgs/3DGS, mnerf360/Mip-NeRF 360}
\pgfmathsetmacro{\yae}{\yab-\HTEM}
\node[vlab] at ({\LABW/2},{(\ya+\yae)/2}) {(a) Pinhole};

\pgfmathsetmacro{\ysepa}{\yae-\BGAP/2}
\draw[sep] (0,\ysepa) -- (1,\ysepa);

\pgfmathsetmacro{\yb}{\ysepa-\BGAP/2}
\qrow{\yb}{\WSIX}{\WSIXP}{fisheye/fig1}{gt/GT, lfpv2/LFP V2, lfp/LFP, fisheye/Fisheye-GS, 3dgut/3DGUT, m360/Mip-NeRF 360}
\pgfmathsetmacro{\ybb}{\yb-\HFSH-\VGAP}
\qrow{\ybb}{\WSIX}{\WSIXP}{fisheye/fig2}{gt/GT, lfpv2/LFP V2, lfp/LFP, fisheye/Fisheye-GS, 3dgut/3DGUT, mnerf360/Mip-NeRF 360}
\pgfmathsetmacro{\ybe}{\ybb-\HFSH}
\node[vlab] at ({\LABW/2},{(\yb+\ybe)/2}) {(b) Fisheye};

\pgfmathsetmacro{\ysepb}{\ybe-\BGAP/2}
\draw[sep] (0,\ysepb) -- (1,\ysepb);

\pgfmathsetmacro{\yc}{\ysepb-\BGAP/2}
\qrow{\yc}{\WSIX}{\WSIXP}{pano/fig1}{gt/GT, lfpv2/LFP V2, omnigs/OmniGS, spags/SPaGS, odgs/ODGS, egonerf/EgoNeRF}
\pgfmathsetmacro{\ycb}{\yc-\HPAN-\VGAP}
\qrow{\ycb}{\WSIX}{\WSIXP}{pano/fig2}{gt/GT, lfpv2/LFP V2, omnigs/OmniGS, spags/SPaGS, odgs/ODGS, egonerf/EgoNeRF}
\pgfmathsetmacro{\yce}{\ycb-\HPAN}
\node[vlab] at ({\LABW/2},{(\yc+\yce)/2}) {(c) Panorama};

\end{tikzpicture}
\vspace{-0.2cm}
\caption{Qualitative comparisons in pinhole, fisheye and panoramic cameras. Details are enlarged in the red boxes for better visibility.}
\label{fig:qualitative}
\vspace{-0.4cm}
\end{figure*}

%% file: sec/figablation.tex
%
%
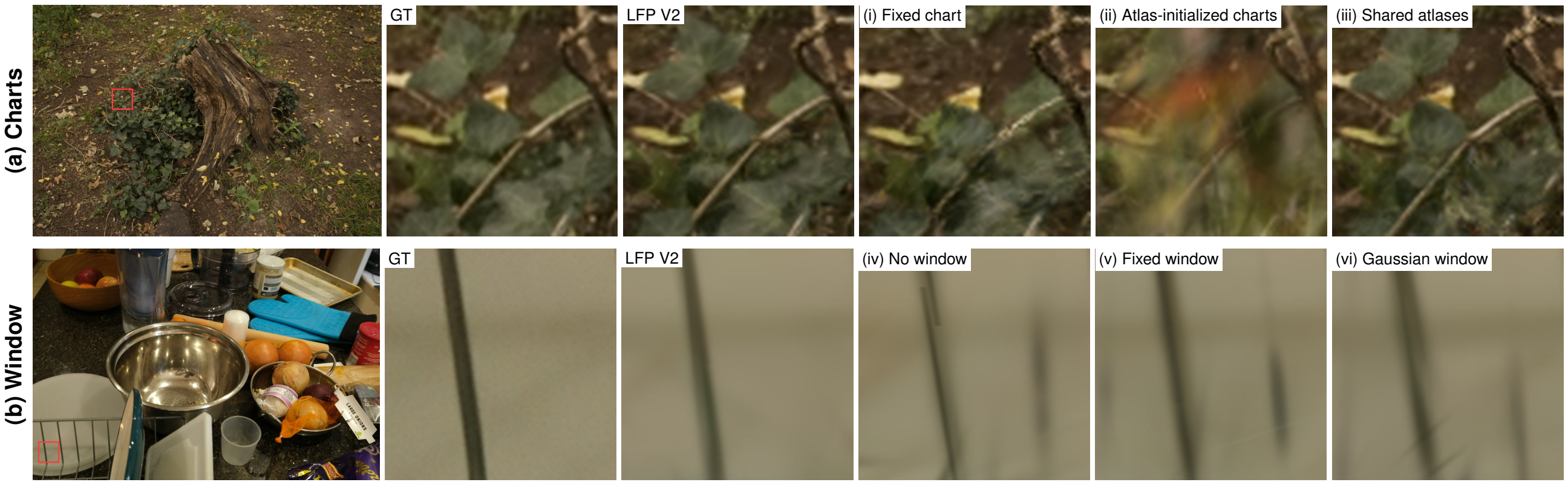
\begin{figure*}[t]
\centering
\providecommand{\FIGROOT}{sec/figure}
%
\def\FIGSCALE{0.98}              
\def\VLABFONT{\scriptsize\sffamily\bfseries}   
\pgfmathsetmacro{\LABW}{0.022}   
\pgfmathsetmacro{\GAP} {0.0035}  
\pgfmathsetmacro{\VGAP}{0.008}   
%
\pgfmathsetmacro{\ARa}{1.509}    
\pgfmathsetmacro{\ARb}{1.499}    
%
\pgfmathsetmacro{\HA}{(1-\LABW-5*\GAP)/(5+\ARa)}
\pgfmathsetmacro{\HB}{(1-\LABW-5*\GAP)/(5+\ARb)}
%
\def\arow#1#2#3#4#5{%
  \pgfmathsetmacro{\wf}{#3*#2}%
  \pgfmathsetmacro{\wfp}{\wf*\FIGSCALE}%
  \node[img] (Q) at (\LABW,#1) {\includegraphics[width=\wfp\textwidth]{\FIGROOT/#4/full}};%
  \pgfmathsetmacro{\wcp}{#2*\FIGSCALE}%
  \foreach \f/\l [count=\i from 0] in {#5}{%
    \pgfmathsetmacro{\xx}{\LABW+\wf+\GAP+\i*(#2+\GAP)}%
    \node[img] (Q) at (\xx,#1) {\includegraphics[width=\wcp\textwidth]{\FIGROOT/#4/\f}};%
    \node[mlab] at (Q.north west) {\l};%
  }}
\begin{tikzpicture}[x={\FIGSCALE\textwidth},y={\FIGSCALE\textwidth},
    img/.style   ={anchor=north west,inner sep=0pt,outer sep=0pt},
    mlab/.style  ={anchor=north west,inner sep=1.1pt,outer sep=0pt,
                   fill=white,font=\tiny\sffamily,text=black},
    vlab/.style  ={rotate=90,anchor=center,font=\VLABFONT}]

\pgfmathsetmacro{\ya}{0}
\arow{\ya}{\HA}{\ARa}{abl/chart/fig}{gt/GT, lfpv2/LFP V2, init/(i) Fixed chart, atlasinit/(ii) Atlas-initialized charts, atlas/(iii) Shared atlases}
\pgfmathsetmacro{\yae}{\ya-\HA}
\node[vlab] at ({\LABW/2},{(\ya+\yae)/2}) {(a) Charts};

\pgfmathsetmacro{\yb}{\yae-\VGAP}
\arow{\yb}{\HB}{\ARb}{abl/window}{gt/GT, lfpv2/LFP V2, nowin/(iv) No window, fixed/(v) Fixed window, gauss/(vi) Gaussian window}
\pgfmathsetmacro{\ybe}{\yb-\HB}
\node[vlab] at ({\LABW/2},{(\yb+\ybe)/2}) {(b) Window};

\end{tikzpicture}
\vspace{-0.2cm}
\caption{Visual ablation on~\cite{barron2022mip}: (a) learnable charts on \emph{stump}, (b) angular windows on \emph{counter}. (i)--(vi) are the variants of Tab.~\ref{tab:ablation}.}
\label{fig:ablation}
\vspace{-0.4cm}
\end{figure*}

%% file: sec/6_conclusion.tex
\section{Future Work and Conclusion}
\label{sec:conclusion}

\noindent\textbf{Future work.}
Our experiments cover static scenes of bounded extent, captured by cameras of known models whose test views lie among the training views. Each of these conditions suggests a direction for future work. First, the number of primitives grows with the extent and detail of a scene, so large and complex scenes call for more compact representations and more efficient optimization. Second, the primitives are static; letting their parameters vary over time would extend LFP to dynamic scenes. Third, since primitive evaluation does not depend on the camera model, other imaging processes, such as rolling-shutter sensors or non-central cameras, could be supported without changing the primitives. We hope these directions will further broaden the applicability of LFP to more diverse scenes.

\noindent\textbf{Conclusion.} This work presents LFP V2, which extends the original LFP setting with two primitive-level adaptations. First, it replaces the fixed shared atlases with learnable primitive-specific local charts, allowing each primitive to independently adapt its ray-space coordinate system through learnable plane orientations and positions. Second, it introduces learnable angular windows to modulate each primitive's compositing contribution according to the query direction, complementing the view-dependent appearance modeling of LFP. These extensions retain the original ray-space formulation while supporting pinhole, fisheye, and panoramic cameras within a unified rendering framework.
Experiments demonstrate that LFP V2 consistently improves over the original LFP, achieving competitive performance across all three camera settings, and generalizes to anti-aliasing, defocus, and transparent-object rendering without task-specific components.

%% file: sec/supplementary.tex
\appendix
\setcounter{figure}{0}
\setcounter{table}{0}
\setcounter{equation}{0}
\renewcommand{\thefigure}{S\arabic{figure}}
\renewcommand{\thetable}{S\arabic{table}}
\renewcommand{\theequation}{S\arabic{equation}}
\renewcommand{\theHfigure}{supp.\arabic{figure}}
\renewcommand{\theHtable}{supp.\arabic{table}}
\renewcommand{\theHequation}{supp.\arabic{equation}}

\newcommand{\R}{\mathbb R}
\newcommand{\bA}{\mathbf A}
\newcommand{\bn}{\mathbf n}
\newcommand{\bq}{\mathbf q}

\section{Model and Rendering Details}\label{sec:model}
LFP assigns primitives to a fixed atlas~\cite{chen2026light}. V2 learns a chart normal and an angular window per primitive. The normal and tangent frame define the local ray slope used by both the spatial response and the window.
\subsection{Parameters and initialization}
\begin{table}[!ht]
\centering\small
\setlength{\tabcolsep}{4pt}
\caption{\textbf{Parameters of one LFP V2 primitive.} Primitive $i$ has $K_{\rm ASG}$ lobes indexed by $k$. The first block is inherited from LFP. Counts include all stored coordinates of unit vectors.}
\vspace{-0.2cm}
\begin{tabular}{lcc}\toprule
Per-primitive field & Scalars & Learned\\\midrule
Anchor $\boldsymbol\mu_i^{st}$ & $2$ & Yes\\
Log disparity $\tilde p_i$ & $1$ & Yes\\
Covariance $(r_i,a_i,\theta_i)$ & $3$ & Yes\\
Opacity logit $\tilde o_i$ & $1$ & Yes\\
Base RGB logits $\mathbf c_i$ & $3$ & Yes\\
ASG RGB amplitudes $\{\mathbf g_i^k\}$ & $3K_{\rm ASG}$ & Yes\\
ASG raw axes $\{\tilde{\boldsymbol\omega}_i^k\}$ & $3K_{\rm ASG}$ & Yes\\
ASG bandwidth, aspect, rotation & $3K_{\rm ASG}$ & Yes\\\midrule
Raw chart normal $\tilde{\mathbf n}_i$ & $3$ & Yes\\
Angular center $\boldsymbol\gamma_i$ & $2$ & Yes\\
Log angular width $\log\beta_i$ & $1$ & Yes\\\midrule
Optimized total ($K_{\rm ASG}=3$) & $43$ & \\
Chart origin $\mathbf Q_i$ & $3$ & No\\\bottomrule
\end{tabular}
\label{tab:parameters}
\end{table}
Each anisotropic spherical Gaussian (ASG) lobe has an RGB amplitude, an axis normalized before use, log mean bandwidth, log aspect ratio and tangent-plane rotation (Table~\ref{tab:parameters}).

Let $\bn_i=\tilde{\mathbf n}_i/\|\tilde{\mathbf n}_i\|$ and let $\mathbf E_i=[\mathbf e_{1,i},\mathbf e_{2,i}]$ form an orthonormal basis of its tangent plane. On the two parallel chart planes $(u,v)$ and $(s,t)$, the first anchor lies at $\mathbf Q_i$. The second anchor $\boldsymbol\mu_i^{st}=(\mu_i^s,\mu_i^t)^\top$ gives the world-space crossing point
\begin{equation}\label{eq:crossing}
 \mathbf P_i=\mathbf Q_i+p_i^{-1}(\bn_i+\mathbf E_i\boldsymbol\mu_i^{st}).
\end{equation}
At fixed orientation, disparity and anchor updates move $\mathbf P_i$ with $\mathbf Q_i$ held fixed. A chart rotation then preserves this updated crossing point by solving Eq.~\eqref{eq:crossing} for $\mathbf Q_i$ in the new frame. We optimize $\tilde p_i$ and $\tilde o_i$, with $p_i=\exp(\tilde p_i)$ and $o_i=\operatorname{sigmoid}(\tilde o_i)$. In the $(s,t)$ plane, $R(\theta_i)$ rotates by angle $\theta_i$. Log scale $r_i$ and log aspect $a_i$ set the eigenvalues of the spatial covariance
\begin{equation}
 \Sigma_i=R(\theta_i)\operatorname{diag}\big(e^{2r_i+a_i},e^{2r_i-a_i}\big)R(\theta_i)^\top.
\end{equation}
The renderer uses the Cholesky factor of this covariance.

We place $\mathbf P_i$ at the input 3D point. With a structure-from-motion track, $\bn_i$ is the normalized mean of the unit camera-to-point directions. We initialize depth $D$ to the mean camera-to-point displacement projected onto $\bn_i$. Without tracks, we sample a training camera whose frustum contains the point and use its unit camera-to-point direction and Euclidean distance for $\bn_i$ and $D$. If none qualifies, we use the nearest training camera's forward axis and its distance to the point. In all cases $p_i=1/\max(D,10^{-3})$, $\boldsymbol\mu_i^{st}=\mathbf0$, and $\mathbf Q_i=\mathbf P_i-\bn_i/p_i$.

For world-space ray direction $\mathbf d$, the chart defines the local slope $\bq_i$ used by the angular window $W_i$:
\begin{equation}
 W_i(\bq_i)=\left(1+\frac{\|\bq_i-\boldsymbol\gamma_i\|^2}{\beta_i^2}\right)^{-1},\qquad
 \bq_i=\frac{\mathbf E_i^\top\mathbf d}{\bn_i^\top\mathbf d}.
\end{equation}
The window starts on the chart axis, with $\boldsymbol\gamma_i=\mathbf0$ and $\beta_i=\tan60^\circ$. As the chart rotates, we express the window center in the transported frame. We constrain each component to $[-\tan20^\circ,\tan20^\circ]$ and the width to $[\tan20^\circ,\tan85^\circ]$.

\subsection{Residual and visibility}
For a camera at $\mathbf o$, the offset between the ray intersection and the $(s,t)$ anchor is $\mathbf r_i=\bA_i+B_i\bq_i$, where
\begin{align}
 \bA_i&=p_i\mathbf E_i^\top(\mathbf o-\mathbf Q_i)-\boldsymbol\mu_i^{st},\\
 B_i&=1-p_i\bn_i^\top(\mathbf o-\mathbf Q_i).
\end{align}
By Eq.~\eqref{eq:crossing}, $\bA_i=p_i\mathbf E_i^\top(\mathbf o-\mathbf P_i)$ is the in-plane offset of the camera from the crossing point, and $B_i=p_i\bn_i^\top(\mathbf P_i-\mathbf o)$ is its signed normal distance to the plane through that point. Both are in units of the plane spacing $1/p_i$. Opposite rays share a slope. The intersection on $\mathbf o+\lambda_i\mathbf d$ lies ahead of the camera when
\begin{equation}
 \lambda_i=\frac{p_i^{-1}-\bn_i^\top(\mathbf o-\mathbf Q_i)}{\bn_i^\top\mathbf d}>0.
\end{equation}

Let $\bar L_i$ be the lower-triangular Cholesky factor of the filtered covariance $\bar\Sigma_i$, and let $s_i^2=\lambda_{\min}(\bar\Sigma_i)$. We skip a primitive if the camera center lies inside its $5\sigma$ support, as determined by
\begin{equation}\label{eq:support}
 \|\bar L_i^{-1}\bA_i\|^2+\frac{B_i^2}{s_i^2}\leq25.
\end{equation}
We use the smaller in-plane standard deviation $s_i$ as the support thickness along the chart normal. We recompute it from the filtered covariance for anti-aliasing and defocus.

Within the $5\sigma$ cutoff, the Gaussian response is $G_i=\exp[-\tfrac12\min(\|\bar L_i^{-1}\mathbf r_i\|^2,20)]$ and the opacity is $\alpha_i=\min(0.99,o_iG_iW_i)$. We skip ray--primitive pairs with $\alpha_i<1/255$ and accumulate color only for blending weights of at least $10^{-4}$. We stop traversing the ray once transmittance falls below $10^{-4}$.

\subsection{Pixel prefilter and tile assignment}
To express half a pixel in residual coordinates, let $z_i$ be camera-axis depth, $R_i=\|\mathbf P_i-\mathbf o\|$ the range, and $f=\max(f_x,f_y)$ for the horizontal and vertical focal lengths in pixels. For a panorama of width $W$ and height $H$, $f_x=W/(2\pi)$ and $f_y=H/\pi$ give pixels per radian. The half-width is
\begin{equation}
\rho_i=\frac{p_i}{2}\begin{cases}
z_i/f,&\text{pinhole},\\
R_i/f,&\text{equidistant fisheye},\\
R_i/\max(f_y,f_x/\cos\vartheta_i),&\text{panorama}.
\end{cases}
\end{equation}
At latitude $\vartheta_i$ of the projected crossing point, the cosine accounts for the closer longitude samples near the poles and is clamped away from zero. This gives $\bar\Sigma_i=\Sigma_i+\rho_i^2 I$, with $I$ the $2\times2$ identity. Section~\ref{sec:apps} covers other resolutions and apertures.

Pinhole and fisheye tile assignment follows LFP~\cite{chen2026light}. We sample the chart residual at the projected crossing point $\mathbf x_0$ and one pixel along each axis. The Jacobian $J_i$ maps pixel offsets $\Delta\mathbf x$ to residual changes, giving the $5\sigma$ ellipse
\begin{equation}
M_i=(\bar L_i^{-1}J_i)^\top(\bar L_i^{-1}J_i),\qquad
\Delta\mathbf x^\top M_i\Delta\mathbf x\leq25.
\end{equation}
For $M_i=\left(\begin{smallmatrix}a&b\\b&c\end{smallmatrix}\right)$, the horizontal and vertical half-extents are $\sqrt{25c/(ac-b^2)}$ and $\sqrt{25a/(ac-b^2)}$. One Newton step, $-J_i^{-1}\mathbf r_i(\mathbf x_0)$, recenters the ellipse. If $|\det(\bar L_i^{-1}J_i)|<10^{-8}$ or the step exceeds 128 pixels, we keep $\mathbf x_0$ and floor the radius at 32 pixels. In the first case we also floor both half-extents at 32 pixels. The ellipse selects tiles. Pixels use exact residuals. We sort by axial depth for pinhole and fisheye views and by range for panoramas, with a near threshold of $0.05$.

\noindent\textbf{Spherical support for panoramas.}
An ellipse in the image plane can miss part of a large panoramic footprint. We bound the support on the sphere from the components of the offset $\bA_i=(A_{i,1},A_{i,2})^\top$ and slope $\bq_i=(q_1,q_2)^\top$. These follow from $\|\bar L_i^{-1}\mathbf r_i\|\leq5$,
\begin{align}
|A_{i,1}+B_iq_1|&\leq5\bar L_{i,11},\label{eq:bounds-x}\\
|A_{i,2}+B_iq_2|&\leq5(\bar L_{i,22}+|\bar L_{i,21}|).\label{eq:bounds-y}
\end{align}
When $B_i\ne0$, these inequalities bound a rectangle of slopes. Its four corners map to unit directions proportional to
\begin{equation}
\operatorname{sign}(C_i)(\bn_i+q_1\mathbf e_{1,i}+q_2\mathbf e_{2,i}),\quad
C_i=p_i^{-1}-\bn_i^\top(\mathbf o-\mathbf Q_i).
\end{equation}
We bound the full $5\sigma$ box by a spherical cap, wrapping longitude and including all longitudes at a covered pole. We start with all tiles if $|B_i|\leq10^{-20}$ or the cap spans at least a hemisphere. Within this candidate set we test forward visibility and replace 5 in Eqs.~\eqref{eq:bounds-x}--\eqref{eq:bounds-y} by $h_i=\sqrt{\min(25,\max(0,2\log(255o_i)+0.25))}$. Since $W_i\leq1$, the Gaussian alone bounds opacity. The $0.25$ margin is in squared Mahalanobis units. At $h_i=0$ the bounds have zero width and any surviving pixel fails the opacity cutoff.

\section{Efficient Implementation}\label{sec:speed}
To speed up LFP~\cite{chen2026light}, we precompute intersection terms and share one ASG color across each footprint. We also cull low-opacity pinhole tiles, reuse active rows in the backward pass and fuse parameter updates.

\noindent\textbf{Precomputing intersection terms.}
LFP intersects each pixel ray with both atlas planes. In V2 we compute $\bA_i,B_i$ once per primitive and view. Each pixel evaluates its residual with three dot products, one reciprocal and two multiply-adds. The thread loading the primitive reconstructs its tangent basis once for the tile. We can cache camera intrinsics and pose across densification steps.

\noindent\textbf{Evaluating appearance once per view.}
LFP evaluates the ASG lobes along each pixel ray. We evaluate them along the direction to the crossing point, $(\mathbf P_i-\mathbf o)/\|\mathbf P_i-\mathbf o\|$, and use that RGB throughout the footprint. This approximation can smooth a highlight that varies across a large primitive.

\noindent\textbf{Culling pinhole tiles.}
With pinhole projection, if the four corner denominators $\bn_i^\top\mathbf d$ share a sign and exceed $10^{-2}$ in magnitude, their slopes enclose a convex quadrilateral. Its squared distance to $\boldsymbol\gamma_i$ gives $a_{\min}^2$. Mapping its corners through $\bq\mapsto\bar L_i^{-1}(\bA_i+B_i\bq)$ gives a second quadrilateral, whose squared distance to the origin gives $m_{\min}^2$. Each distance is zero inside the quadrilateral and otherwise the minimum over its four edge segments. Hence
\begin{equation}
 \alpha_i\leq o_i\exp[-\min(m_{\min}^2,20)/2]
       (1+a_{\min}^2/\beta_i^2)^{-1}.
\end{equation}
We skip the tile for this primitive if all intersections are behind the camera, if $m_{\min}^2>1.02\times25$, or if 1.02 times the opacity bound is below $1/255$. The $10^{-4}$ blending-weight cutoff applies later, during compositing. We use the same bound on the whole image in preprocessing and keep grazing or sign-changing regions for pixel evaluation.

\noindent\textbf{Reusing active rows and fusing updates.}
We pack primitive attributes and record the active warp rows during rendering so the backward pass can revisit them directly. Fused kernels handle parameter decoding, Adam, the appearance budget and the harmful-contribution update. For anti-aliasing and defocus we decode separately so we can modify the covariance before rasterization.

\noindent Table~\ref{tab:trainingtime} reports 30,000 training iterations per scene on one NVIDIA H100 PCIe at the benchmark resolutions ($2\times$ downsampling indoors, $4\times$ outdoors). We use NerfBaselines iteration timings for 3DGS and time the training loop for LFP and V2, excluding initialization, evaluation and saving.
\begin{table}[t]\centering\small
\caption{\textbf{Mean training time over the nine Mip-NeRF 360 scenes.}}
\begin{tabular}{lrrr}\toprule
 & 3DGS & LFP & LFP V2\\\midrule
Mean time (min) & 16.43 & 30.85 & \textbf{10.64}\\\bottomrule
\end{tabular}
\label{tab:trainingtime}\end{table}

\section{Panoramic Cameras and Densification}\label{sec:pano}
LFP supports pinhole and fisheye cameras~\cite{chen2026light}. Extending it to panoramas requires sorting primitives in both hemispheres and deciding which views should count toward densification when every direction lies inside the image.
\subsection{Camera and initialization}
For pixel center $(u,v)$ in a $W\times H$ equirectangular image, we convert longitude $\phi$ and latitude $\vartheta$ to a camera-space ray,
\begin{align}
 \phi&=2\pi(u/W-1/2),\\
 \vartheta&=\pi(1/2-v/H),\\
 \mathbf d_{\rm cam}&=\begin{pmatrix}\sin\phi\cos\vartheta\\-\sin\vartheta\\\cos\phi\cos\vartheta\end{pmatrix}.
\end{align}
We rotate $\mathbf d_{\rm cam}$ into world space for residual evaluation and blending. Since camera-axis depth is negative in the rear hemisphere, we clip and sort by range.

Seam crossings require wrapped tile bounds, and closer longitude samples near the poles require a latitude-dependent filter (Sec.~\ref{sec:model}).

We use the ODGS point clouds and splits~\cite{lee2024odgs}: 11 OmniBlender scenes ($2000\times1000$, 25 train/25 test) and 12 Ricoh360 scenes ($1920\times960$, 50/50), with black backgrounds. We center a Fibonacci sphere on the mean training-camera center. Its radius is three times the 98th percentile of point distances from that center. Of 20,000 directions we keep those more than $2^\circ$ from every input point direction. We project each retained point into every training panorama and sample the nearest pixel, wrapping longitude and clamping latitude. We initialize color with the channel-wise median across views, then optimize it with the other primitives. Occasional occlusions have limited influence on the median, but a foreground surface seen in most views can bias it. The densification extent is 5.0 in point-cloud units. After densification we disable opacity and harmful-contribution decay to preserve isolated far layers.

\subsection{Contribution-aware observation count}
LFP~\cite{chen2026light} divides the accumulated gradient by the number of views passing the visibility test. In a panorama, even an occluded primitive can pass in nearly every view, diluting the gradient from views that see it.

At training step $k$, let $\alpha_{x,i}$ be primitive $i$'s opacity at pixel $x$ and $T_{x,i}$ the transmittance along that ray just before it reaches $i$. We sum the blending weights over the sampled view's pixel grid $\mathcal I_k$:
\begin{equation}
 w_i^{(k)}=\sum_{x\in\mathcal I_k}T_{x,i}\alpha_{x,i}.
\end{equation}
Let $\chi_i^{(k)}$ equal one if the projected radius is positive and zero otherwise. Within each densification interval, $N_i$ counts visible steps with weight at least $\tau$:
\begin{equation}
 N_i=\sum_k \chi_i^{(k)}\,\mathbf1[w_i^{(k)}\geq\tau],\qquad \tau=5.657.
\end{equation}
The gradient sum includes every visible step, even below $\tau$. For the anchor's $s$ coordinate, $G_{i,s}$ accumulates the magnitude of the training loss derivative with respect to $\mu_i^s$, weighted by $1/\sqrt{D_i^{(k)}}$ for chart depth $D_i^{(k)}$:
\begin{equation}
 G_{i,s}=\sum_k \chi_i^{(k)}\,(D_i^{(k)})^{-1/2}
 \left|\frac{\partial\mathcal L_k}{\partial\mu_i^s}\right|.
\end{equation}
Here $\mathcal L_k$ is the loss at step $k$, and chart depth is $D_i^{(k)}=\max(10^{-6},1/\max(p_i^{(k)},10^{-3}))$ for disparity $p_i^{(k)}$. Replacing $\mu_i^s$ by the second anchor coordinate $\mu_i^t$ or by log disparity $\tilde p_i$ gives $G_{i,t}$ or $G_{i,d}$, respectively. We densify a primitive if $N_i\geq1$ and its score satisfies
\begin{equation}
 S_i=\frac{\sqrt{G_{i,s}^2+G_{i,t}^2+G_{i,d}^2}}{N_i}\geq2\times10^{-5}.
\end{equation}

On Garden, we counted how many primitives each rule selected per pass. For $\tau=5.657$, the new-to-original count ratio averaged 0.99 over 13 passes with at least 600,000 primitives. We fix this threshold for all 23 panoramas.

Cloning, splitting and pruning follow LFP, and weight collection ends with densification at step 10,000. Children inherit the parent's chart normal and window. A split preserves the anchor direction, while a clone's offset in $\boldsymbol\mu^{st}$ can shift it. Child colors are sampled by equirectangular projection.

\onecolumn\raggedbottom
\section{Application Protocols}\label{sec:apps}
We use LFP's footprint model for both changes in sampling resolution and defocus. For transparent objects we fit the observed view-dependent appearance directly.
\subsection{Single-scale training, multi-scale anti-aliasing}\label{sec:aa}
\begingroup\setlength{\columnsep}{30pt}\begin{multicols}{2}
We follow LFP's test-time covariance and opacity correction~\cite{chen2026light}. For central ray residual $\mathbf r$ and pixel offset $\boldsymbol\delta\sim\mathcal N(0,\Sigma_{\rm pix})$ in residual coordinates, the untruncated Gaussian $g_i(\mathbf r)=e^{-\mathbf r^\top\Sigma_i^{-1}\mathbf r/2}$ averages to
\begin{equation}
\mathbb E_{\boldsymbol\delta}[g_i(\mathbf r-\boldsymbol\delta)]
=\sqrt{\frac{\det\Sigma_i}{\det(\Sigma_i+\Sigma_{\rm pix})}}
e^{-\frac12\mathbf r^\top(\Sigma_i+\Sigma_{\rm pix})^{-1}\mathbf r}.
\end{equation}
The pixel covariance broadens the footprint and lowers its peak. Since training already includes a pixel filter, we correct opacity relative to the training footprint. The angular window and compositing use the central ray.

Let $v_{\rm ref}$ be the training filter variance. For target variance $v_t$ and normalization variance $v_n$, the filtered covariance $\Sigma'_i$ and corrected peak opacity $o'_i$ are
\begin{align}
 \Sigma'_i&=\Sigma_i+v_tI,\\
 o'_i&=o_i\min\left(1,\sqrt{\frac{\det_{\rm eff}(\Sigma_i+v_nI)}{\det_{\rm eff}(\Sigma_i+v_tI)}}\right).
\end{align}
For $M=\Sigma_i+vI$, we use $\det_{\rm eff}M=M_{11}\max(M_{22}-M_{12}^2/M_{11},10^{-6})$. This matches the rasterizer's floor on the second squared Cholesky diagonal. We disable the native filter after adding $v_t$. For downsampling by $s\in\{1,2,4,8\}$, box averaging gives the variance correction $\gamma(s)$:
\begin{align}
 v_t&=\gamma(s)s^2v_{\rm ref},\quad v_n=\gamma(s)v_{\rm ref},\\
 \gamma(s)&=\frac{(1-s^{-2})/12+s^{-2}/4}{1/4}.
\end{align}
For zoom-in, $v_t=v_n=v_{\rm ref}$ preserves the training footprint. At the training scale the opacity ratio is one. Following Mip-Splatting~\cite{yu2024mip}, we train on Mip-NeRF 360 at $1/8$ resolution and rescale intrinsics using the rounded image sizes. For synthetic zoom-out we train at full resolution, box-filter the RGBA references and composite them on white (Fig.~\ref{fig:aa-qual}).

\end{multicols}\endgroup
\begin{center}\begin{minipage}{\linewidth}\centering\includegraphics[width=.84\linewidth]{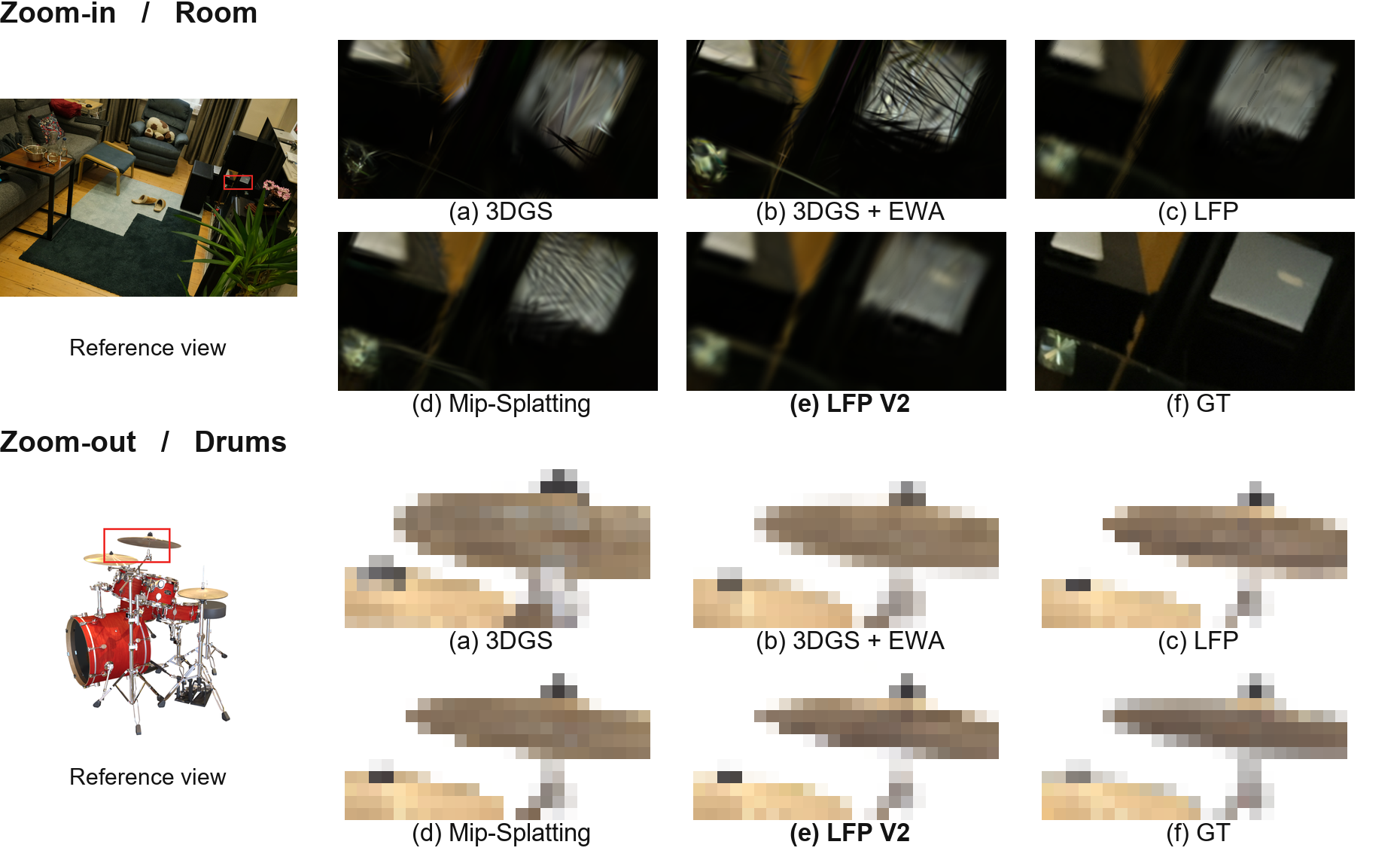}
\captionof{figure}{\textbf{Anti-aliasing after single-scale training.} At $8\times$ the training resolution (top), Mip-Splatting (d) produces diagonal ripples on the gray panel. V2 (e) reduces the ripples, although the panel edges are softer than in GT (f). At $1/8$ resolution (bottom), the cymbal rim in (e) is closer in width to (f) than the thicker rim in (d). All methods use the same crop. We enlarge low-resolution pixels by nearest neighbor.}\label{fig:aa-qual}\end{minipage}\end{center}

\clearpage
\subsection{Defocus deblurring and refocusing}
\begingroup\setlength{\columnsep}{30pt}\begin{multicols}{2}
Following LFP~\cite{chen2026light}, we learn log focus distance $\log F$ and log aperture gain $\log K$ per blurred view. Let $\mathbf d_0$ be the chief ray scaled to unit camera-axis depth and $U\in\mathbb R^{3\times2}$ the camera horizontal and vertical axes in world coordinates. For $\mathbf d(\boldsymbol\xi)=\mathbf d_0+U\boldsymbol\xi$, the two entries of $\boldsymbol\xi$ are offsets in normalized image-plane coordinates. The Jacobian mapping these offsets to the chart residual is
\begin{equation}
 H_i=\frac{B_i}{\bn_i^\top\mathbf d_0}
 \left[\mathbf E_i^\top U-\bq_i(\mathbf d_0)(\bn_i^\top U)\right].
\end{equation}
For a primitive at camera-axis depth $z_i$, we approximate the offsets by a zero-mean Gaussian with per-axis standard deviation $\sigma_i$. The Jacobian maps that blur into the covariance of the primitive,
\begin{equation}\label{eq:dof}
 \sigma_i=\tfrac12K|F^{-1}-z_i^{-1}|,\qquad
 \Sigma'_i=\Sigma_i+\sigma_i^2H_iH_i^\top.
\end{equation}
At $z_i=F$ the aperture term vanishes, so primitives on the focal plane retain their sharp footprint. Elsewhere we render with the Cholesky factor of $\Sigma'_i$, using the chief ray for visibility and compositing. We differentiate through $\Sigma_i$ and $\sigma_i$ with $H_i$ fixed. If $z_i\leq0.05$ or any entry of $H_i$ has magnitude at least 100, we set $\sigma_i=0$ for this update.

On the Deblur-NeRF scenes~\cite{ma2022deblur}, we train for 20,000 iterations with a learning rate of $0.02$ for the lens parameters. We disable opacity decay. Since opacity is fitted to the blurred observations, we omit the determinant correction during training. For sharp test views we remove the aperture term (Fig.~\ref{fig:deblur}). For refocusing, we hold the trained scene fixed and vary $F$ and $K$ in Eq.~\eqref{eq:dof}. Since opacity is now fixed, we compensate for the new footprint as in LFP, using $o'_i=o_i\min(1,L_{11}L_{22}/(L'_{11}L'_{22}))$. We use the Cholesky factor $L$ of the trained covariance directly, without an additional floor. For $L'$, refocusing factors the widened covariance and floors each new diagonal at $10^{-4}$. This ratio uses the factors before rasterization, whereas anti-aliasing uses the rasterizer's effective determinant (Fig.~\ref{fig:refocus}).

\end{multicols}\endgroup
\begin{center}\includegraphics[width=\linewidth]{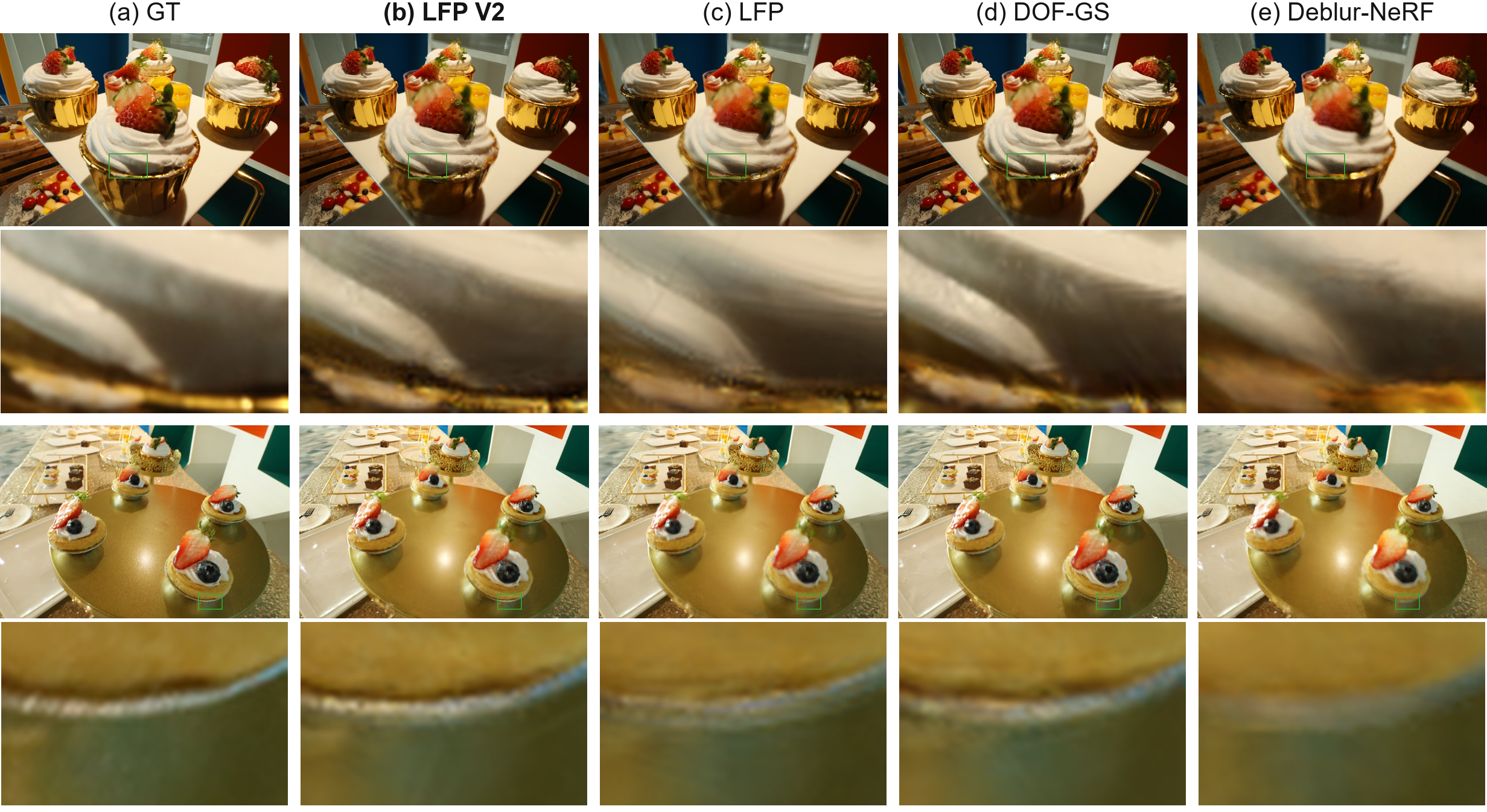}
\captionof{figure}{\textbf{Sharp test views after training on defocused images.} The crops show the rim of the cupcake wrapper and the edge of the gold tray. Both edges are more distinct in V2 than in LFP or Deblur-NeRF. DOF-GS gives a similar result along parts of both edges.}\label{fig:deblur}\end{center}
\begin{center}\begin{minipage}{\linewidth}\centering\includegraphics[width=\linewidth]{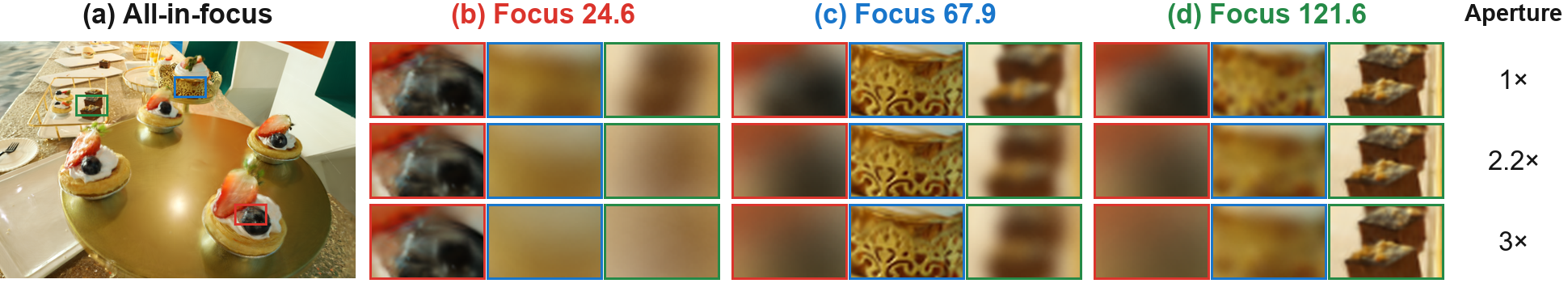}
\captionof{figure}{\textbf{Refocusing the same trained scene.} The boxes in (a) mark the foreground berry (red), the gold filigree (blue) and the chocolates behind it (green). Each group in (b--d) repeats these three crops from left to right. The focus distance, in scene units, increases from (b) to (d). Within each group the aperture gain increases from top to bottom, relative to $K=1.10$.}\label{fig:refocus}\end{minipage}\end{center}
\subsection{Transparent objects}

We use the provided train/test image lists for Ball, Glass, Pen and WineGlass and follow the COLMAP training setup of LFP~\cite{chen2026light}. V2 uses the main paper's RGB, DSSIM and ASG-budget loss, with weights 0.05 for DSSIM and 0.005 for the budget. We use learning rates of $10^{-3}$ for the chart normal and $0.003$ for the angular center and log width. Both LFP and V2 freeze ASG appearance at step 15,000 and train geometry and base color through step 30,000.

\begin{center}\includegraphics[width=1\textwidth]{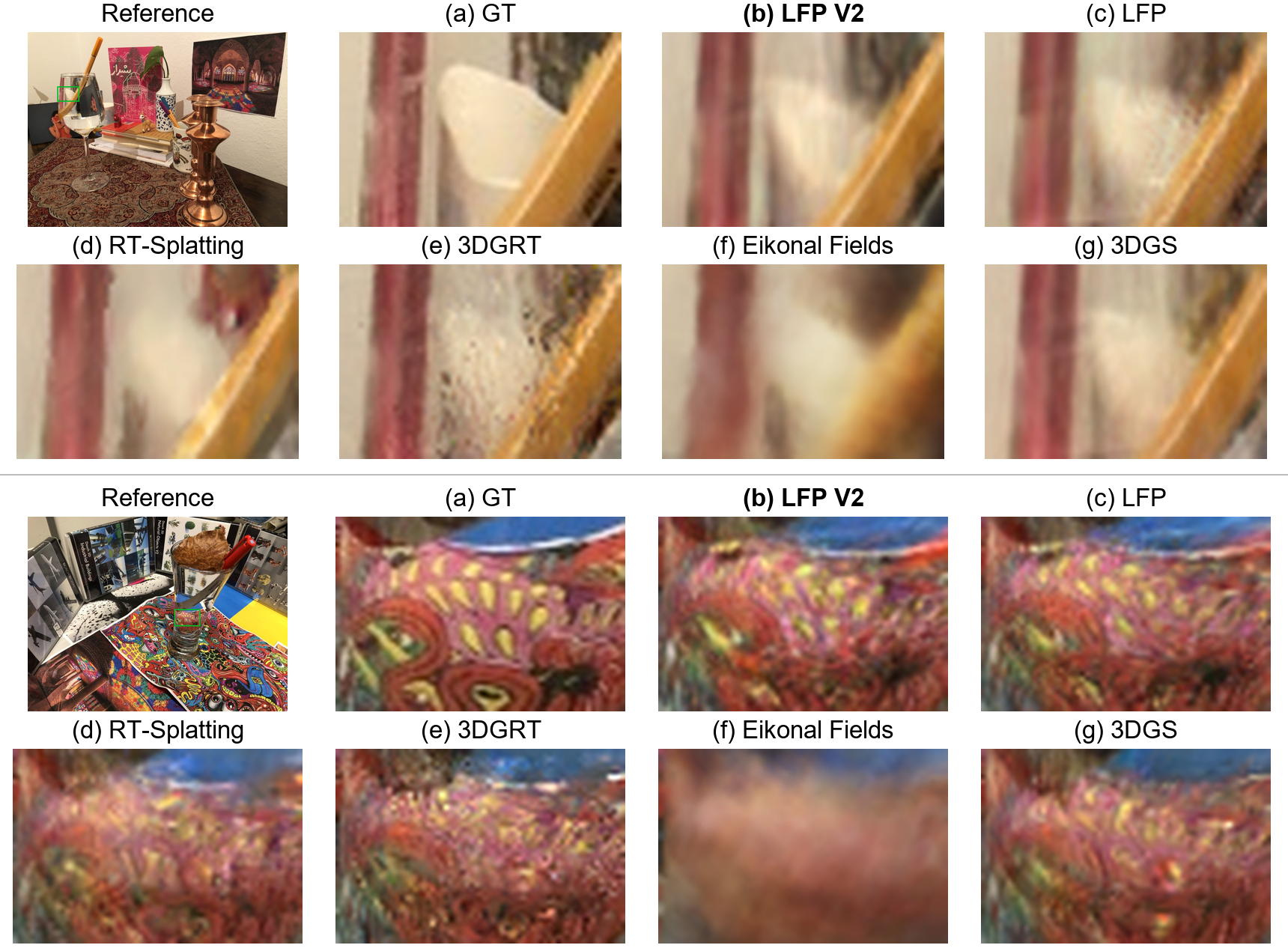}
\captionof{figure}{\textbf{Held-out views of transparent objects.} The crops show the pale surface beside the pencil in WineGlass and the patterned cloth seen through the glass in Pen. In the lower row, V2 retains several yellow marks on the cloth, although their outlines are softer than in GT.}\label{fig:transparent}\end{center}
\clearpage
\section{Additional Novel Views}\label{sec:visual}
Figures~\ref{fig:fisheye}--\ref{fig:pano-extra} show held-out views. Each reference image marks the region enlarged for all methods in that row.
\subsection{Fisheye cameras}
The ScanNet++ crops show the vent holes below the window, the highlight on the tiled wall, and the blue rim against the wall.

\begin{center}\includegraphics[width=.94\textwidth]{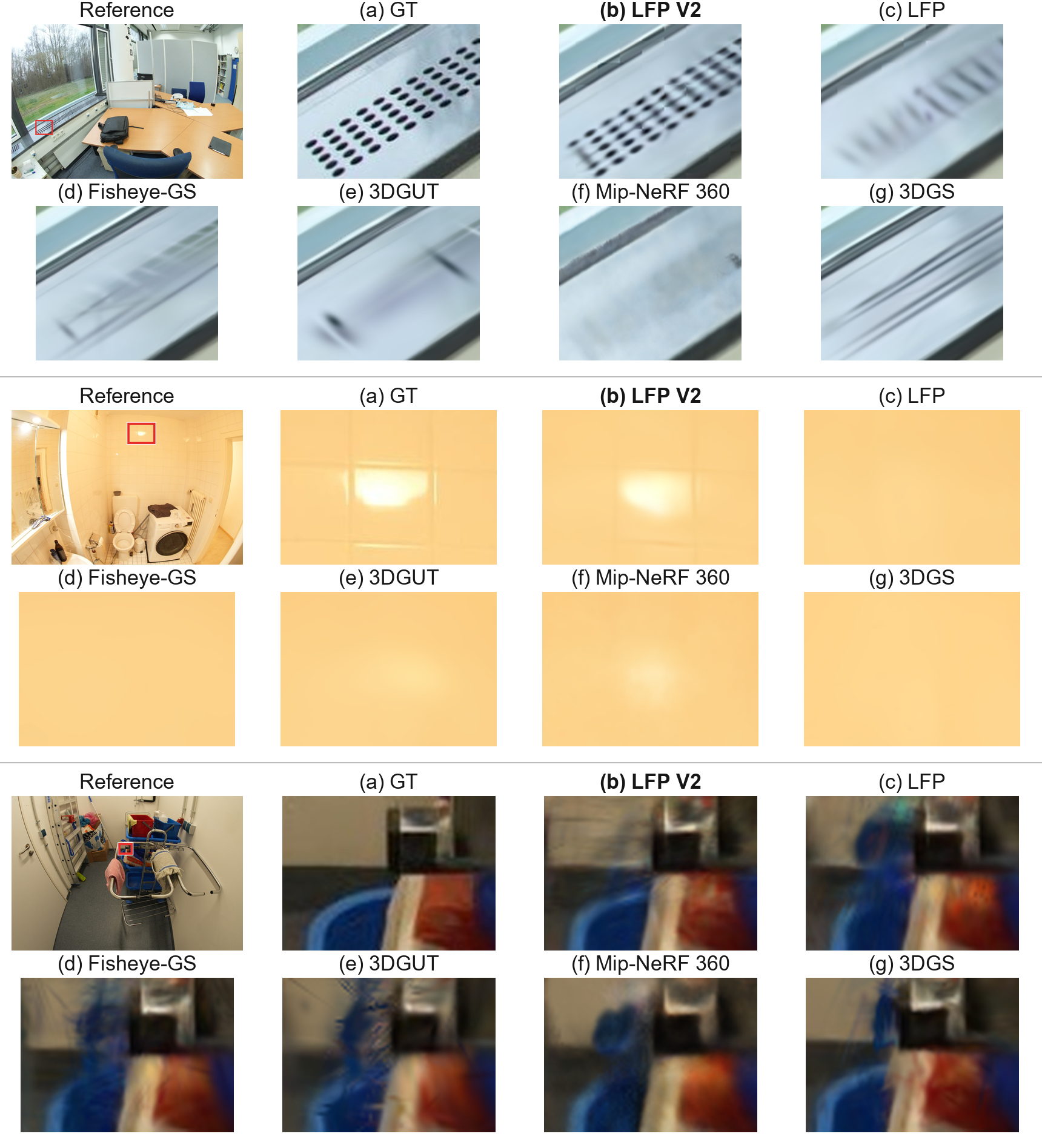}
\captionof{figure}{\textbf{Fisheye views on ScanNet++.} V2 resolves the rows of vent holes (top) and the highlight on the tiled wall (middle). In the bottom photograph the blue rim ends below a horizontal edge. The five baselines carry blue into the background above it. V2 preserves more of the background color, though the rim itself remains soft.}\label{fig:fisheye}\end{center}
\clearpage
\subsection{Pinhole cameras: Mip-NeRF 360}
The Flowers crop shows adjacent red petals and green leaves. In Bonsai, dark strips separate bright reflections. In Room, a gray patch is visible behind the dark foreground.

\begin{center}\includegraphics[width=1\textwidth]{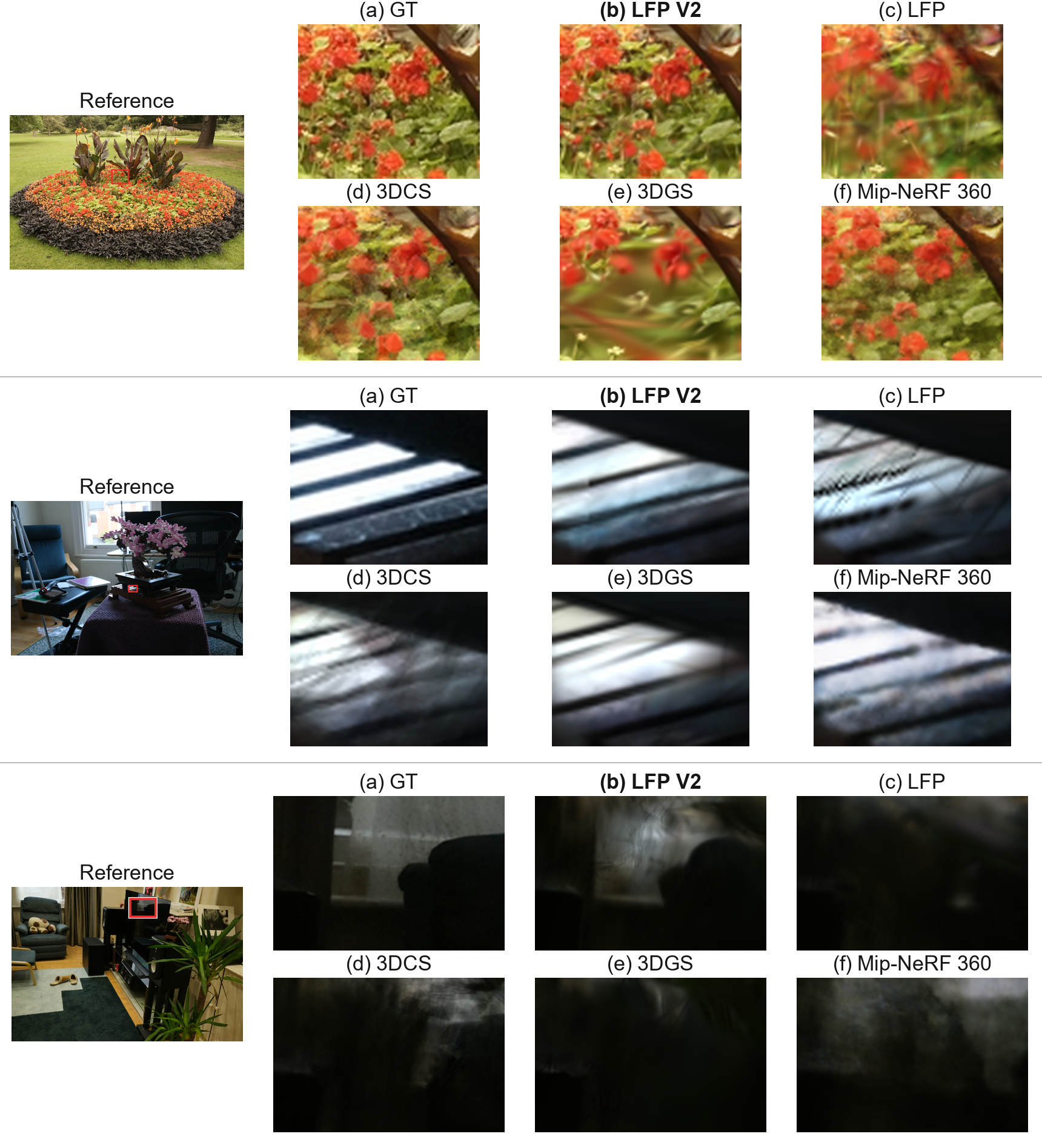}
\captionof{figure}{\textbf{Held-out views on Mip-NeRF 360.} In Flowers, V2 separates red flower heads from the surrounding leaves where LFP smears the two colors together. In Bonsai, dark strips separate the bright bands in GT and remain visible in V2. In Room, the gray patch behind the dark foreground is visible in V2 but nearly disappears in LFP.}\label{fig:nvs1}\end{center}
\clearpage
\subsection{Pinhole cameras: Tanks and Temples}
Courthouse and Francis show the distant steps and treetops. Playground shows the flecked surface of a nearby waste bin.

\begin{center}\includegraphics[width=.87\textwidth]{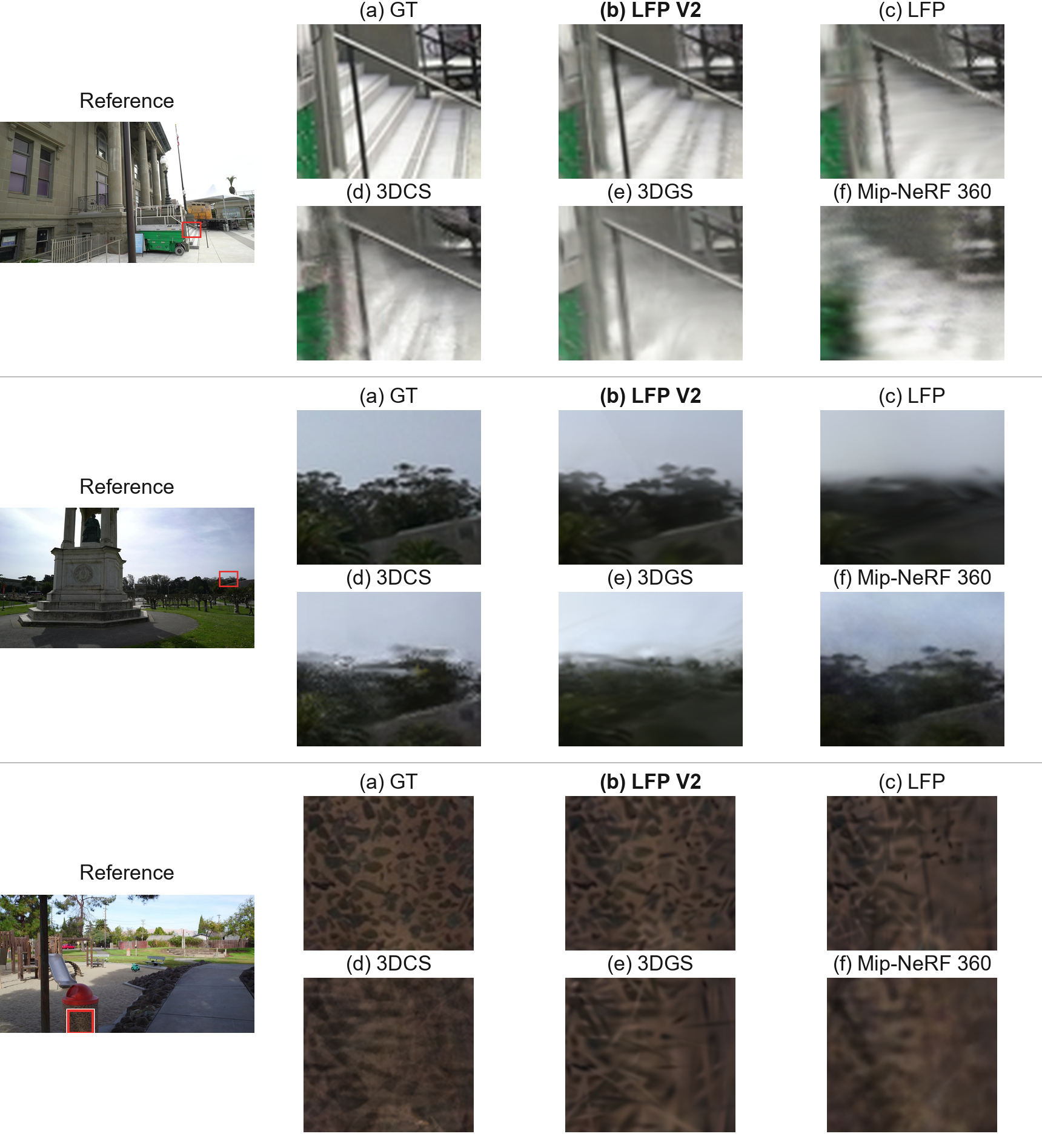}
\captionof{figure}{\textbf{Held-out views on Tanks and Temples.} Below the handrail (top), several steps remain distinct in V2 but merge in LFP. At the skyline (middle), V2 separates the treetops while losing some of the fine foliage. On the bin (bottom), V2 retains individual dark flecks where 3DGS stretches them into streaks.}\label{fig:nvs2}\end{center}
\clearpage
\subsection{Panoramic cameras}
Red boxes mark the rail joint in Bridge, the flowers in Fisher Hut and the gap in Bricks.
\par\begingroup\centering\captionsetup{skip=3pt}
\includegraphics[width=.915\linewidth]{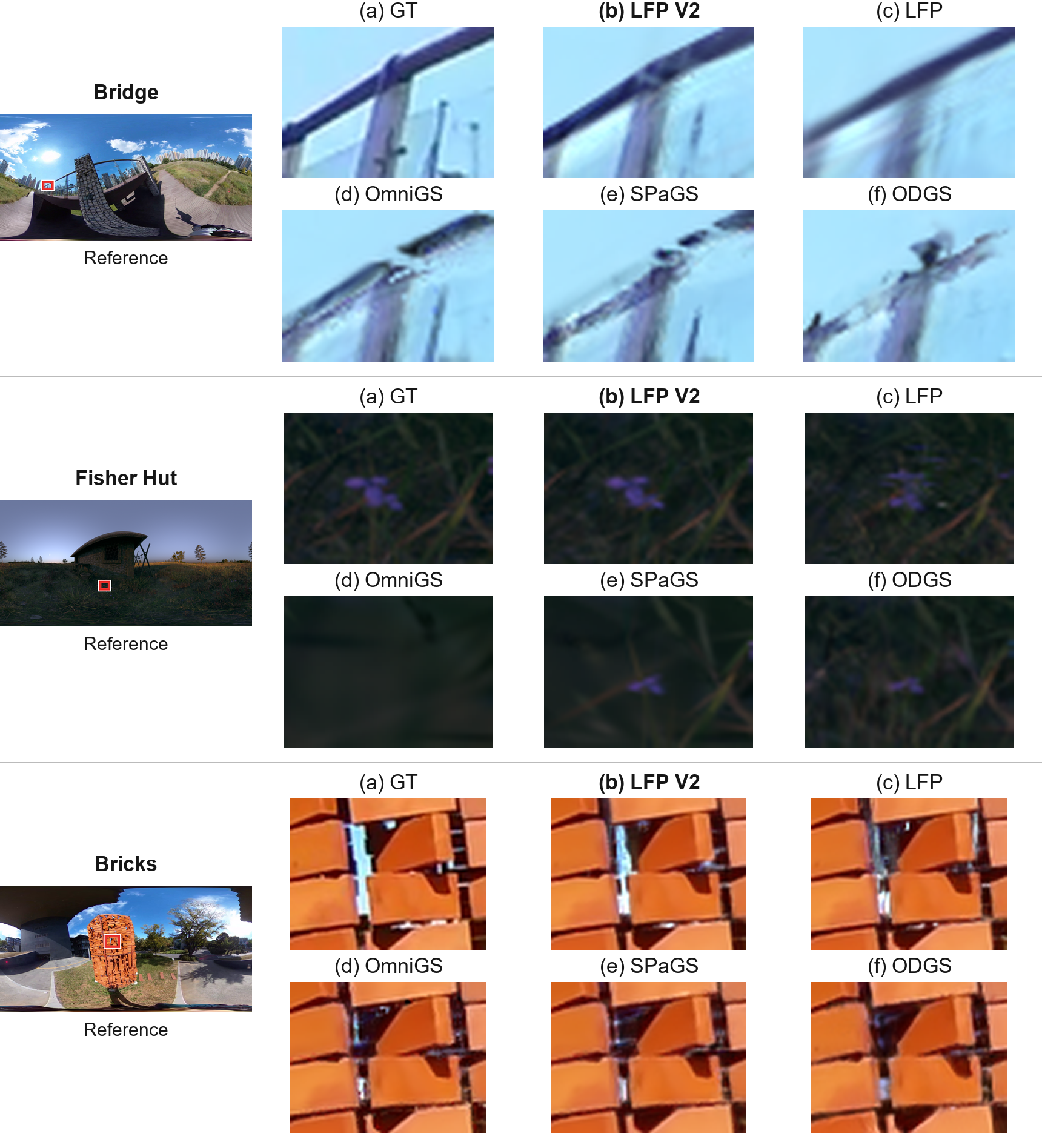}\par
\captionof{figure}{\textbf{Ricoh360 and OmniBlender.} V2 retains the rail joint, the flower cluster and the sliver of sky between bricks.}\label{fig:pano-extra}
\par\endgroup